\documentclass[10pt,twocolumn,letterpaper]{article}
\usepackage[pagenumbers]{cvpr}

\usepackage{multirow}
\usepackage{float}
\usepackage{placeins}
\usepackage{amssymb}
\newcommand{\datasetYes}{\textcolor{green}{$\checkmark$}}
\newcommand{\datasetNo}{\textcolor{red}{$\times$}}
\newcommand{\datasetCount}[1]{#1$\times$\,\datasetYes}
\providecommand{\method}{EgoWrist}

\definecolor{cvprblue}{rgb}{0.21,0.49,0.74}
\usepackage[pagebackref,breaklinks,colorlinks,allcolors=cvprblue]{hyperref}
\def\confName{CVPR}
\def\confYear{2027}
\title{
EgoWrist: Reconstructing World-Space Hand Interaction \\from Head and Wrist Videos
}
\author{%
Naru Suzuki$^{1,3}$\quad
Takehiko Ohkawa$^{1}$\quad
Satoshi Ikehata$^{1,2}$\\[3pt]
Yoichi Sato$^{1}$\quad
Shuhei Kurita$^{2,3}$\\[6pt]
{\normalsize $^{1}$The University of Tokyo\quad $^{2}$National Institute of Informatics}\\
{\normalsize $^{3}$NII LLMC}%
}

\hypersetup{
  pdftitle={EgoWrist: Reconstructing World-Space Hand Interaction from Head and Wrist Videos},
  pdfauthor={Naru Suzuki, Takehiko Ohkawa, Satoshi Ikehata, Yoichi Sato, Shuhei Kurita}
}
\begin{document}
\makeatletter
\twocolumn[{\@maketitle\begin{center}
\includegraphics[width=0.97\textwidth]{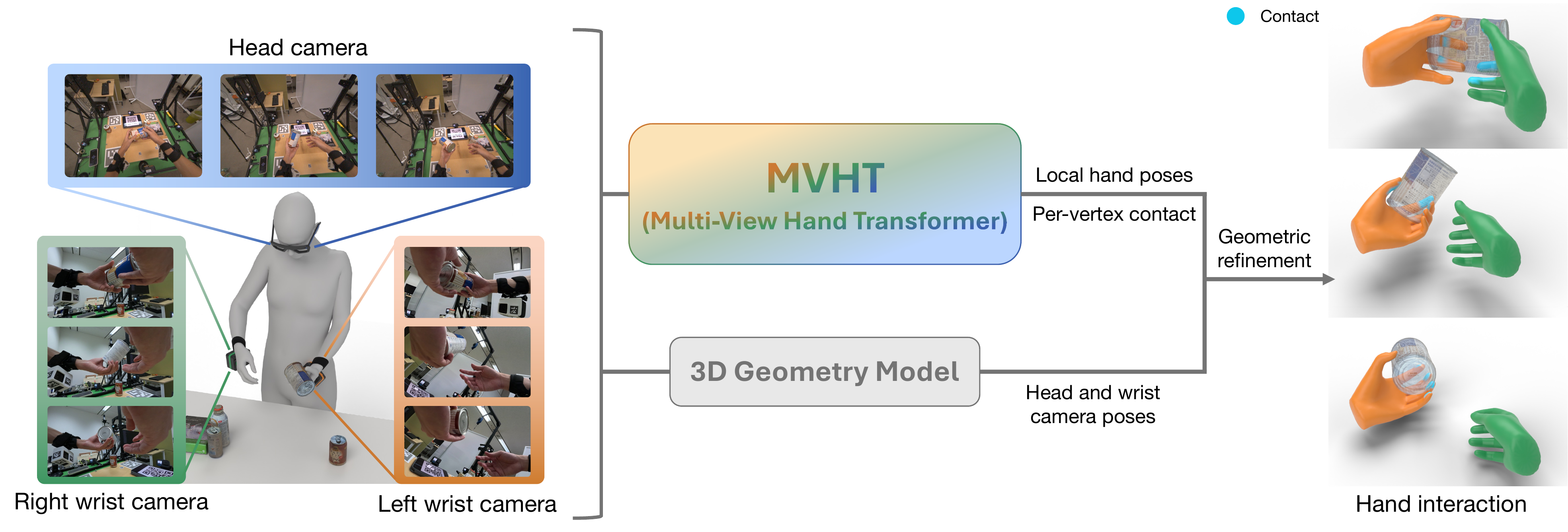}\\[3pt]
\begin{minipage}{\textwidth}\raggedright\small
\refstepcounter{figure}\label{fig:teaser}Figure~\thefigure. \textbf{EgoWrist: hand interaction from head and wrist videos.} Wrist views reveal fingers and contact regions hidden from the head camera. From synchronized head and wrist RGB videos, we reconstruct world-space hand motion and estimate hand--object contact (cyan). Objects are not reconstructed; annotated poses are used for visualization.
\end{minipage}
\end{center}
}]
\makeatother
\raggedbottom
\begin{abstract}
Reconstructing hand motion and contact from egocentric video is important for AR/VR and robot learning. Egocentric hand reconstruction has largely focused on head-mounted video, while human demonstrations for robotics are increasingly recorded with head and wrist cameras. Head views alone often miss fingers and contact regions due to occlusion or a limited field of view; wrist views provide complementary observations. We present \method{}, a framework for reconstructing world-space hand motion and estimating dense hand--object contact from synchronized head and dual-wrist RGB videos. EgoWristSynth provides motion-capture-based synthetic supervision for training, while EgoWristReal provides bare-hand recordings with multiview-fitted annotations for evaluation. Our Multi-View Hand Transformer (MVHT) adapts a pretrained single-view prior to fuse information from a variable number of head, wrist, or external views for framewise pose estimation. A contact head predicts dense contact from these features. We initialize camera trajectories with a feed-forward 3D transformer and use image observations and wrist-camera attachment constraints to refine world-space hand motion. On EgoWristReal, our full pipeline achieves the lowest hand-motion errors among the evaluated pipelines and the highest contact F1 and AP under the reported protocols. In conventional multiview settings, MVHT outperforms baselines on ARCTIC, HO3D, and OakInk. Project~page: {\fontsize{9.5}{12}\selectfont\def\UrlBreaks{\do\:}\url{https://narusuzuki.github.io/projects/egowrist/}}.
\end{abstract}

\section{Introduction}

Reconstructing hand motion and hand--object contact from egocentric video supports AR/VR~\cite{umetrack,hot3d} and robot learning~\cite{simdex}. 
Egocentric recordings have enabled the reconstruction of the wearer's full-body motion and global wrist trajectories~\cite{egoallo}, but recovering detailed finger articulation and hand--object contact remains challenging. Fingers can be occluded by the hand or the manipulated object, or move out of frame, leaving much of the manipulation unobserved from the head-mounted view. Complementary views from \textit{dual wrist cameras} can help address these visibility limitations. Human demonstration datasets for robot learning increasingly combine head and wrist cameras~\cite{egoscale,egosuite}.

Existing hand reconstruction models, however, are not designed specifically for synchronized head and dual-wrist views. Strong pretrained models such as HaMeR~\cite{hamer} and WiLoR~\cite{wilor} have substantially improved single-image hand reconstruction. Video-based methods recover world-space hand motion~\cite{hawor,handflow,dewhand,mint}, while multiview methods combine external views to resolve ambiguities in individual images~\cite{poemv2,hggt}. Reconstruction from head and wrist views remains comparatively underexplored, partly because synchronized recordings with suitable hand annotations are scarce. Some datasets obtain hand-pose measurements using sensing gloves, which alter the appearance of the hands and may hinder visual inference~\cite{egotouch,egoscale}. In bare-hand recordings, automatically estimated poses require independent validation before they can serve as evaluation references~\cite{hoi2026,egoviz120}. An independent benchmark is therefore needed to assess how much wrist observations improve reconstruction during bare-hand object manipulation. Turning this improved visibility into accurate world-space hand motion requires geometric consistency between reconstructed hands and moving cameras.

We introduce \method{}, a framework comprising synthetic training data, a real-world benchmark, and a method for reconstructing hand motion and contact from synchronized head and dual-wrist videos. EgoWristSynth renders motion-capture sequences from head and wrist cameras to supervise hands and cameras. For real-world evaluation, EgoWristReal provides recordings of bare-hand object manipulation annotated using independent external cameras. Our Multi-View Hand Transformer (MVHT) adapts a strong pretrained single-view hand prior to fuse a variable number of views and estimate framewise hand pose and contact. To recover world-space motion, we initialize camera trajectories with VGGT-$\Omega$~\cite{vggtomega} and refine world-space hand motion using image observations and wrist-camera attachment constraints. We also evaluate MVHT in conventional multiview settings on ARCTIC~\cite{arctic}, HO3D~\cite{ho3d}, and OakInk~\cite{oakink}.

Our contributions are threefold:
\begin{itemize}
    \item We introduce EgoWristSynth for training with motion-capture-based hand and camera supervision, and EgoWristReal for evaluating reconstruction of bare-hand interactions from head and wrist videos, with 3D hand annotations obtained by fitting MANO to observations from eleven synchronized external cameras that are independent of the evaluated views.
    \item We propose a reconstruction method combining MVHT for variable-view hand pose estimation, a contact head for dense hand--object contact, and geometric refinement for world-space hand motion.
    \item We evaluate hand motion and contact reconstruction on EgoWristReal and multiview hand pose estimation on ARCTIC, HO3D, and OakInk, comparing existing methods and assessing wrist inputs and model components.
\end{itemize}

\begin{table*}[!t]
\caption{\textbf{Comparison of datasets with head and wrist cameras.}}
\label{tab:dataset_comparison}
\centering
\footnotesize
\setlength{\tabcolsep}{4pt}
\begin{tabular*}{\textwidth}{@{\extracolsep{\fill}}lccccll}
\toprule
Dataset & Head & Wrist & Exo & \shortstack{Object\\manipulation} & Hands in video & Hand pose annotation \\
\midrule
EgoTouch~\cite{egotouch} & \datasetYes & \datasetYes & \datasetNo & \datasetYes & Gloves & Glove \\
EgoScale (aligned)~\cite{egoscale} & \datasetYes & \datasetYes & \datasetNo & \datasetYes & Gloves & Glove \\
April Glove~\cite{aprilglove} & \datasetYes & \datasetYes & \datasetNo & \datasetYes & Gloves & Glove \\
TouchScale~\cite{touchscale} & \datasetYes & \datasetYes & \datasetNo & \datasetYes & Gloves & None \\
EgoSuite (EgoPro)~\cite{egosuite} & \datasetYes & \datasetYes & \datasetNo & \datasetYes & Not reported & Not reported \\
EgoViz-120~\cite{egoviz120} & \datasetYes & \datasetYes & \datasetNo & \datasetYes & Bare & Vision estimation \\
WristP$^2$~\cite{wristpp} & \datasetYes & \datasetYes & \datasetCount{1} & \datasetNo & Markers & Markers \\
NymeriaPlus~\cite{nymeriaplus} & \datasetYes & \datasetYes & \datasetCount{1} & \datasetYes & Fingerless gloves & None \\
Hoi!~\cite{hoi2026} & \datasetYes & \datasetYes & \datasetCount{2} & \datasetYes & Bare & Aria MPS \\
\midrule
EgoWristReal (ours) & \datasetYes & \datasetYes & \datasetCount{11} & \datasetYes & Bare & Multiview fitting \\
\bottomrule
\end{tabular*}
\end{table*}

\section{Related Work}

\paragraph{Hand reconstruction.}
3D hand reconstruction has been studied from single images, videos, and multiple views~\cite{egohandbench,hand3dsurvey}. HaMeR~\cite{hamer} and WiLoR~\cite{wilor} provide strong single-view hand priors, while EgoForce~\cite{egoforce} exploits forearm cues. Video-based methods extend reconstruction to world-space hand motion~\cite{hawor,handflow,stablehand,dewhand,mint}. Multiview methods combine observations to resolve ambiguities in individual images, with calibrated or estimated cameras~\cite{poemv2,hggt,omnihands}. S2DHand~\cite{s2dhand} uses cross-view constraints to adapt a single-view estimator to a target camera pair. HGGT~\cite{hggt} builds on a pretrained VGGT backbone to jointly predict hand meshes and camera poses from variable numbers of uncalibrated views. We instead learn feed-forward multiview fusion on top of a pretrained single-view hand model, and combine it with geometric refinement for world-space hand motion from moving head and wrist cameras.

\paragraph{Hand--object contact estimation.}
Dense contact estimation predicts which parts of the hand surface touch an object. HACO~\cite{haco} addresses class and spatial imbalance in contact annotations through balanced sampling and vertex-level loss reweighting. HOPE~\cite{hope} predicts per-vertex contact and pressure from monocular video using temporal hand features and heterogeneous supervision. EgoPHI~\cite{egophi} estimates dense contact and 3D force distributions on hand and object meshes from a single egocentric RGB image and known object geometry. These methods infer contact from a single viewpoint, which cannot directly observe contact regions occluded by the hand or object. We instead combine synchronized head and wrist features to estimate contact from complementary observations.

\paragraph{Head- and wrist-mounted camera datasets.}
Head-view datasets support hand reconstruction through multiview fitting, motion capture, or device tracking~\cite{assemblyhands,arctic,hot3d,show3d,egodex}. Head-and-wrist recordings have also been collected for activity recognition~\cite{miladl}, body motion~\cite{egosim,nymeriaplus}, tactile sensing~\cite{egotouch,touchscale}, and robot learning~\cite{egoscale,egosuite}. Their suitability for evaluating visual hand reconstruction depends on both the annotation source and the recorded hand appearance (Table~\ref{tab:dataset_comparison}). Glove-based recordings provide hand measurements but show instrumented hands rather than bare hands~\cite{egotouch,egoscale}; bare-hand recordings such as Hoi! provide device-estimated hand keypoints~\cite{hoi2026}. WristP$^2$ provides motion-capture-fitted hand meshes for planar input and mid-air gestures~\cite{wristpp}, rather than bimanual object manipulation. These datasets motivate an evaluation setting that combines bare-hand object manipulation, head and dual-wrist images, and hand annotations obtained from external cameras. EgoWristReal provides this setting.

\begin{figure}[t]
\centering
\includegraphics[width=\columnwidth]{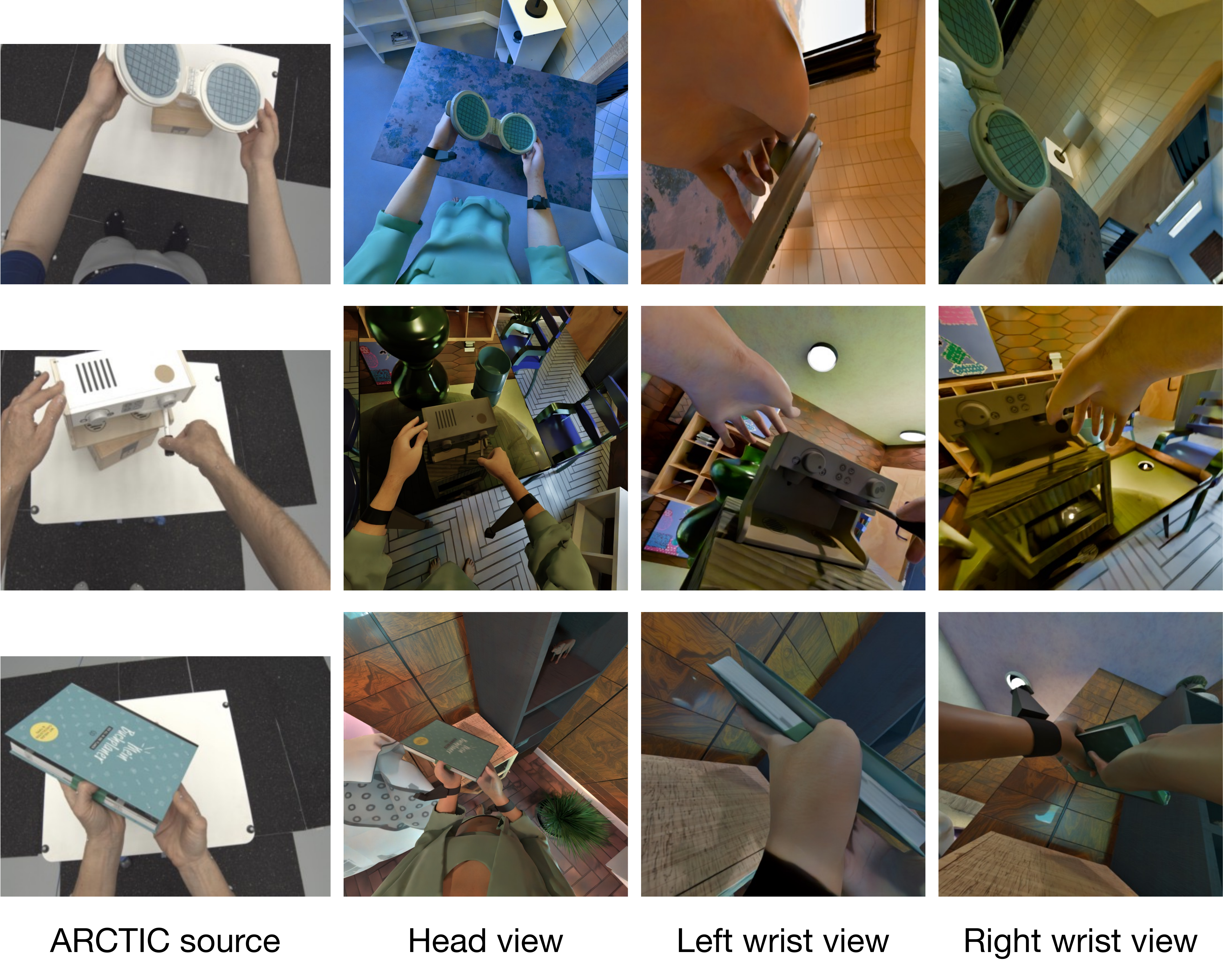}
\caption{\textbf{EgoWristSynth: synthetic head and wrist views.} Each row pairs an input frame from ARCTIC~\cite{arctic} with rendered head, left-wrist, and right-wrist views of the same interaction.}
\label{fig:synth_data}
\end{figure}

\begin{figure*}[!t]
\centering
\includegraphics[width=\textwidth]{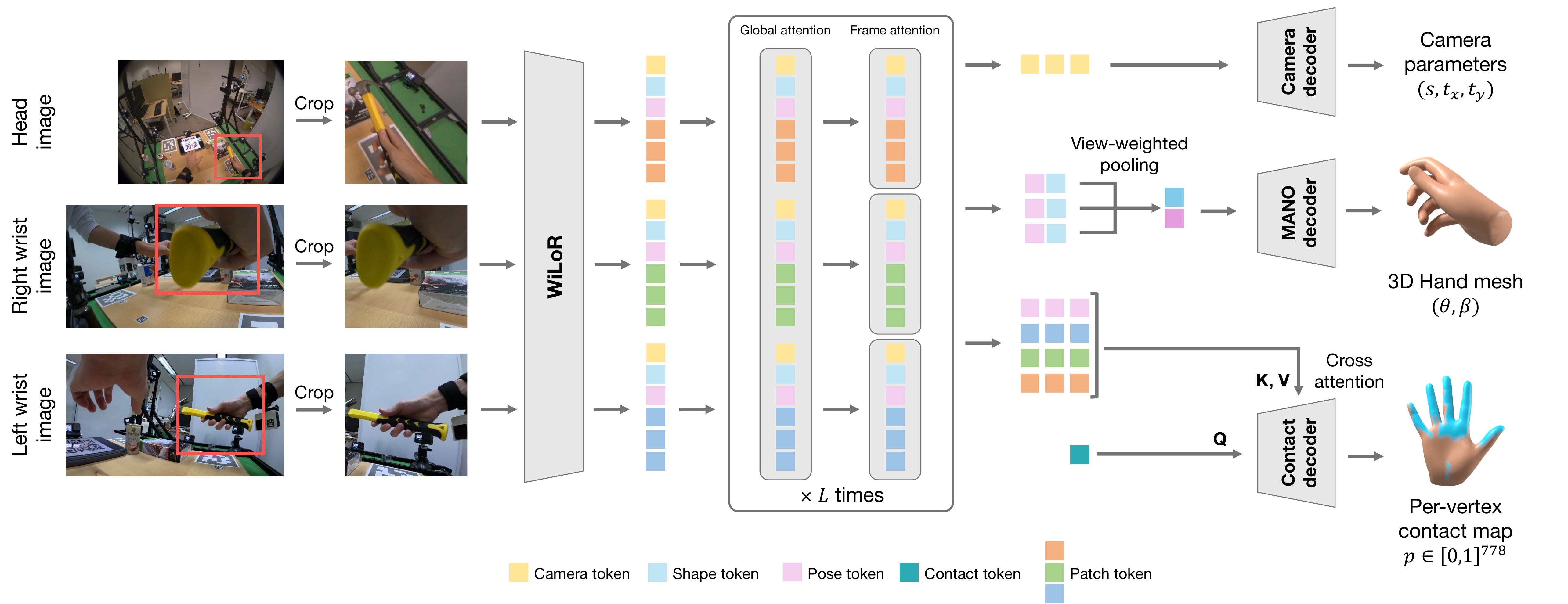}
\caption{\textbf{Overview of MVHT.} A pretrained WiLoR~\cite{wilor} encoder extracts pose, shape, camera, and patch tokens from each view. Alternating frame attention within each view and global attention across all views integrates complementary observations. View-weighted pooling combines local-pose and shape tokens across views, while root-orientation and camera tokens remain view-specific. A contact token cross-attends to the pose, shape, and patch tokens of all views to predict a contact probability for each of the 778 MANO vertices.
}
\label{fig:architecture}
\end{figure*}

\section{Dataset}
\label{sec:dataset}
Learning and evaluating hand reconstruction from head and wrist videos requires synchronized observations with corresponding 3D hand and camera annotations. Existing head-and-wrist datasets offer limited coverage of bare-hand object manipulation with these annotations (Table~\ref{tab:dataset_comparison}). We therefore construct EgoWristSynth for training and EgoWristReal for evaluation in real environments.

\subsection{EgoWristSynth}
\label{sec:egowristsynth}
We render synchronized head and dual-wrist RGB views using motion-capture recordings of hand--object interactions (Figure~\ref{fig:synth_data}). Our source sequences come from ARCTIC~\cite{arctic}, which provides fitted body and hand motion, object models, and head-camera trajectories. We use only ARCTIC p1 training subjects as motion sources. For each clip, we attach two cameras to sampled forearm mounts and render all three views of the same 150-frame motion. We sample wrist-camera placement, orientation, and intrinsics to cover different mounting conditions. We use 400 training clips, totaling 180K RGB images across the three synchronized views.

For appearance, we use BEDLAM2 body skin and garments~\cite{bedlam2} and DART hand textures~\cite{dart}. Indoor scenes combine rooms from Infinigen Indoors~\cite{infinigenindoors} with procedurally assembled rooms using ReplicaCAD furniture~\cite{replicacad} and ambientCG materials. We vary lighting with area lights and Poly Haven HDRIs. The rendered data provide supervision for 3D hand pose, camera trajectories, visibility, and geometry-derived hand--object contact.

\subsection{EgoWristReal}
\label{sec:egowristreal}
\paragraph{Capture setup.}
EgoWristReal contains 501K images across all cameras, capturing five participants manipulating 18 types of objects. The capture setup is illustrated in the supplementary material. Participants wear an Aria Gen 2 head-mounted camera and two GoPro cameras, one attached to each wrist. We record RGB video from all three wearable cameras during bare-hand object manipulation. Eleven additional GoPro cameras remain fixed around the workspace and record the same interactions from external viewpoints. All thirteen GoPro cameras record RGB video at $3840 \times 2160$ resolution and approximately 60 fps. The external recordings support multiview hand annotation; only the head and wrist videos are used for reconstruction. EgoWristReal is used only for testing. We compare methods on a common set of 236 test clips of 5\,s each.

\paragraph{3D hand--object annotation.}
We annotate hands and objects using only the eleven fixed cameras, independently of the head and wrist images used for reconstruction. We apply the pretrained single-view WiLoR~\cite{wilor} independently to each fixed view, then triangulate its 2D joint predictions and fit MANO~\cite{mano} across views to obtain world-space 3D hand meshes and joints. We acquire textured meshes for 17 object types using ObjectScanner~\cite{objectscanner} and represent the chopstick with a tapered cylinder. We align these models to SAM~2~\cite{sam2} masks using multiview silhouettes. Following HACO~\cite{haco}, we label a hand vertex as contact when it lies within 10\,mm of the object surface. The supplementary material details calibration, annotation, and annotation-quality evaluation against manual 2D labels.

\setcounter{topnumber}{2}
\section{Method}
\label{sec:method}
Our goal is to reconstruct hand motion and dense hand--object contact from synchronized head and dual-wrist RGB videos, with both hands represented in a shared world coordinate system. Camera intrinsics are known; camera trajectories and wrist-camera attachment positions are unknown. To achieve this goal, MVHT combines the available views to estimate framewise hand pose, and a contact head uses its fused features to predict per-vertex contact (Sec.~\ref{sec:handweave}). We then initialize camera trajectories with VGGT-$\Omega$~\cite{vggtomega} and refine world-space hand motion using image observations and wrist-camera attachment constraints (Sec.~\ref{sec:hand_camera_refinement}).

\begin{table*}[!t]
\centering\footnotesize
\setlength{\tabcolsep}{4pt}
\caption{\textbf{Hand motion reconstruction on EgoWristReal} (five participants, 236 clips, mm, $\downarrow$). Head and Head + Wrist indicate the hand-pose inputs. VGGT-$\Omega$ estimates the shared head trajectory from all three videos. We linearly interpolate missing predictions before scoring all annotated hand-times. Low / Medium / High denote 0--5 / 6--10 / 11--21 of the 21 joints hidden in the head view.}
\label{tab:layout_main}
\begin{tabular*}{\textwidth}{@{}c@{\hspace{5pt}}l@{\extracolsep{\fill}}cccccc@{}}
\toprule
 & & \multicolumn{4}{c}{PA-MPJPE} & & \\
\cmidrule(lr){3-6}
 & Method & Low & Medium & High & Avg & WA-MPJPE & W-MPJPE \\
\midrule
\multirow{5}{*}{\rotatebox[origin=c]{90}{Head}} & WiLoR~\cite{wilor} + VGGT-$\Omega$ & 6.06 & 6.42 & 8.95 & 7.25 & 64.71 & 100.05 \\
 & HaWoR~\cite{hawor} & 6.94 & 7.41 & 9.68 & 8.11 & 74.13 & 104.39 \\
 & HandFlow~\cite{handflow} & 7.15 & 7.49 & 9.25 & 8.08 & 76.27 & 105.79 \\
 & MINT~\cite{mint} & 7.69 & 8.16 & 9.82 & 8.63 & 70.90 & 101.55 \\
 & EgoForce~\cite{egoforce} + VGGT-$\Omega$ & 7.55 & 7.59 & 9.16 & 8.13 & 84.30 & 140.60 \\
\midrule
\multirow{4}{*}{\rotatebox[origin=c]{90}{\scriptsize Head + Wrist}} & WiLoR (joint avg.) + VGGT-$\Omega$ & \underline{5.97} & \underline{6.07} & \underline{7.67} & \underline{6.59} & \underline{64.54} & \underline{99.55} \\
 & POEM-v2~\cite{poemv2} + VGGT-$\Omega$ & 14.88 & 14.63 & 17.71 & 15.70 & 99.69 & 154.30 \\
 & HGGT~\cite{hggt} + VGGT-$\Omega$ & 6.54 & 6.96 & 9.43 & 7.72 & 78.83 & 116.76 \\
 & \method{} & \textbf{5.23} & \textbf{5.43} & \textbf{6.87} & \textbf{5.88} & \textbf{54.37} & \textbf{84.10} \\
\bottomrule
\end{tabular*}
\end{table*}

\begin{figure*}[t]
\centering
\includegraphics[width=\textwidth]{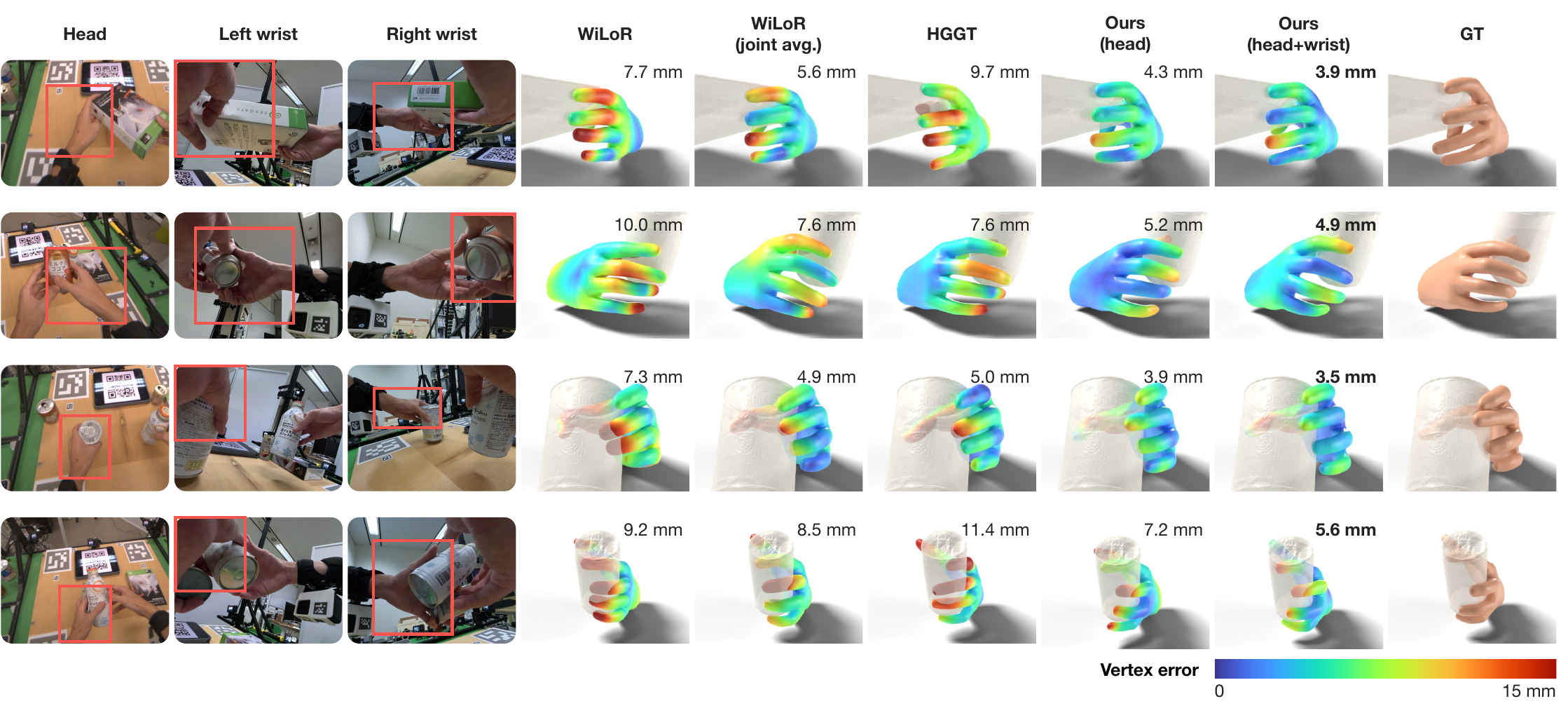}
\caption{\textbf{Qualitative comparison of local hand pose.} WiLoR (joint avg.) averages per-view joints in the predicted hand-local frame. Colors show per-vertex error after Procrustes alignment (blue to red: 0--15\,mm); numbers report PA-MPJPE (mm), best in bold. GT denotes reference meshes; objects are shown at their annotated poses. Red boxes indicate the target hand.}
\label{fig:qualitative}
\label{fig:qual_local_pose}
\end{figure*}

\subsection{Multi-View Hand Transformer}
\label{sec:handweave}
\label{sec:multiview_temporal_hand_pose}
Given hand crops from a variable number of views, MVHT estimates shared hand articulation and shape and predicts which hand vertices touch an object. Our design adds multiview feature fusion to a pretrained single-view hand model while retaining its pretrained decoders. It also predicts view-specific hand orientations and camera parameters $(s,t_x,t_y)$, where $s$ is the projection scale and $(t_x,t_y)$ are the translations for each hand crop. MVHT operates independently on each frame; camera trajectories, world-space hand placement, and temporal refinement are handled separately in Sec.~\ref{sec:hand_camera_refinement}.

We train pose and contact separately, keeping the pose network fixed during contact training.

\noindent\textbf{Multiview hand pose.} Let $\mathcal V$ denote the available cameras and $I_{t,v}$ a hand crop at time $t$ from view $v$. A binary mask identifies missing observations. The WiLoR~\cite{wilor} encoder produces 16 pose tokens (one root-orientation token and 15 local-pose tokens for finger articulation), one shape token, one camera token, and 192 patch tokens per view.

Following the alternating-attention design of VGGT~\cite{vggt}, two fusion blocks alternate frame attention (self-attention within each view) with global attention (attention over all available views). Missing views are masked. A shared scoring function learns weights across views for each local-pose token and the shape token. The weights are normalized with a softmax, allowing different joints to draw on different observations. We apply view-weighted pooling to the 15 local-pose tokens and the shape token using these learned weights; root-orientation and camera tokens remain view-specific.

WiLoR's pretrained pose, shape, and camera decoders predict shared articulation and shape, together with view-specific root orientation and camera parameters. We train the ViT encoder and fusion layers with these decoders fixed.

\noindent\textbf{Stage 1: pose training.} We train the encoder and fusion layers with
\begin{equation}
\mathcal L_{\mathrm{pose}}=\mathcal L_{\mathrm{hand}}+\lambda_{3D}\mathcal L_{\mathrm{3D}}+\lambda_R\mathcal L_R
+\lambda_{2D}\mathcal L_{\mathrm{2D}}+\mathcal L_{\mathrm{valid}}.
\label{eq:pose_loss}
\end{equation}
Here, $\mathcal L_{\mathrm{hand}}$ supervises local joints, mesh vertices, MANO parameters, and per-view joint predictions. The remaining terms supervise root-relative camera-frame joints, root orientation, and crop-normalized 2D reprojection, while penalizing invalid projection scales and depths. We apply supervision where the corresponding annotations are available; loss details and weights are given in the supplementary material.

\noindent\textbf{Stage 2: contact training.}\label{sec:contact_estimation} With the pose network fixed, we train a contact head on the fused pose, shape, and patch tokens from all available views. A learned query cross-attends to these tokens through a two-layer transformer decoder, followed by a linear layer that predicts contact probabilities for the 778 MANO vertices. Missing views are masked.

We train on synthetic and public hand--object data with geometry-derived contact labels. The objective combines HACO's class-balanced vertex loss~\cite{haco} with soft-F1 and pairwise ranking terms. Architecture, training data, loss details, and ablations of the loss terms and input tokens are given in the supplementary material.

\subsection{Geometric refinement of hand motion}
\label{sec:hand_camera_refinement}
Extending framewise hand estimates to world-space motion requires three forms of consistency: (1) the hands must be placed in a shared world coordinate system while agreeing with the image observations; (2) hand placement must respect the physical attachment between each wrist and its camera, even as the cameras move relative to one another; and (3) the reconstructed motion must remain smooth over time. We address these requirements through multiview reprojection, a wrist-camera attachment constraint, and temporal regularization, respectively.

\noindent\textbf{1. World-space placement.} We initialize the head and wrist-camera trajectories jointly from all three videos using VGGT-$\Omega$~\cite{vggtomega}, and combine them with MVHT's local articulation and view-specific hand orientation. Let $(\hat R^H_t,\hat{\mathbf c}^H_t)$ and $(\hat R^b_t,\hat{\mathbf c}^b_t)$ denote the initialized head and wrist-camera poses for side $b\in\{l,r\}$. We optimize the wrist-root position $\mathbf u_{t,b}$ in the head-camera frame and a small hand-rotation correction. The resulting hand pose is constrained by the robust reprojection loss $\mathcal L_{\mathrm{2D}}$ across the head and available wrist views. The 2D targets are MVHT's own per-view joint projections; we omit the wrist and thumb-base joints because the wrist cameras can occlude them. Wrist inputs are masked for head-only conditions.

\noindent\textbf{2. Wrist-camera attachment.} The wrist root should remain approximately fixed in its attached camera's coordinate frame. We represent this relationship by one vector $\mathbf m_b$ per side, shared across the clip. To account for errors in the initial camera positions, we also optimize a head-to-wrist baseline scale $\beta_b$ and per-frame wrist-camera translation corrections $\boldsymbol\delta_{t,b}$. The world-space wrist root $\mathbf W_{t,b}$ and corrected wrist-camera center $\mathbf c^b_t$ are given by
\begin{equation}
\begin{gathered}
\mathbf W_{t,b}=\hat R^H_t\mathbf u_{t,b}+\hat{\mathbf c}^H_t,\qquad
\mathbf c^b_t=\hat{\mathbf c}^H_t+\beta_b\bigl(\hat{\mathbf c}^b_t-\hat{\mathbf c}^H_t\bigr)+\boldsymbol\delta_{t,b},\\
\hat R^{b\top}_t\bigl(\mathbf W_{t,b}-\mathbf c^b_t\bigr)\approx\mathbf m_b .
\end{gathered}
\label{eq:hand_camera_mount}
\end{equation}
The attachment loss $\mathcal L_{\mathrm{attach}}$ robustly penalizes deviations from this relation, linking hand placement to the moving wrist cameras. The metric hand model provides a scale reference for refining the head-to-wrist baseline.

\noindent\textbf{3. Temporal regularization.} We penalize acceleration of the wrist roots and camera centers, together with changes in the hand-rotation corrections. These terms form $\mathcal L_{\mathrm{temp}}$ and suppress frame-to-frame fluctuations.

\noindent\textbf{Objective.} We refine each clip at inference time by minimizing
\begin{equation}
\begin{aligned}
\mathcal L_{\mathrm{motion}} ={}&
\lambda_{\mathrm{2D}}\mathcal L_{\mathrm{2D}}
+\lambda_{\mathrm{attach}}\mathcal L_{\mathrm{attach}}\\
&+\lambda_{\mathrm{temp}}\mathcal L_{\mathrm{temp}}
+\lambda_{\mathrm{reg}}\mathcal L_{\mathrm{reg}} .
\end{aligned}
\label{eq:motion_objective}
\end{equation}
Here, $\mathcal L_{\mathrm{reg}}$ penalizes large wrist-camera translation and hand-rotation corrections, as well as invalid depths. Camera rotations, intrinsics, and local articulation remain fixed, and no reference camera trajectory is used. Weights, normalization scales, and runtime are provided in the supplementary material.

\begin{figure*}[t]
\centering
\includegraphics[width=\textwidth]{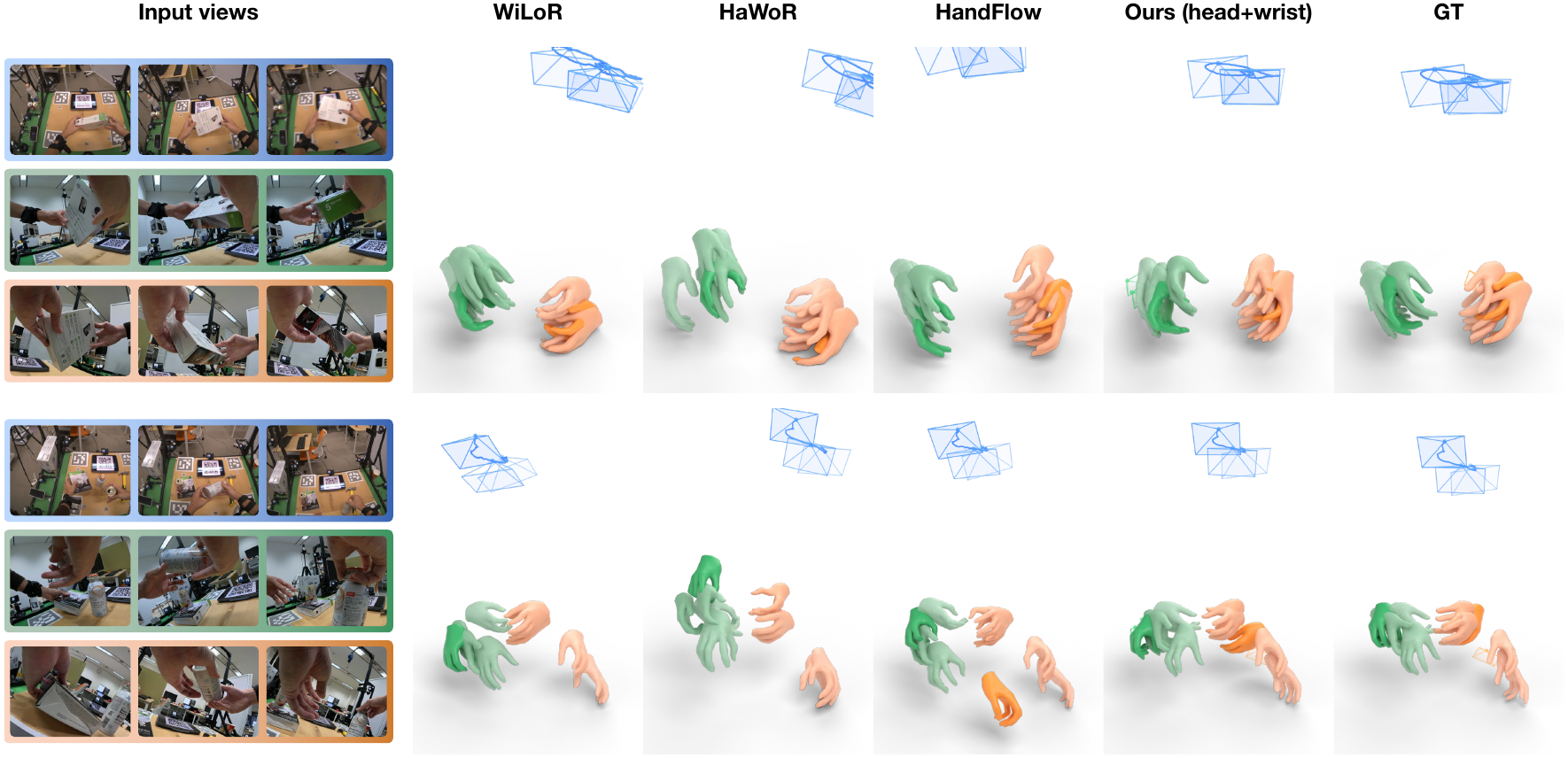}
\caption{\textbf{Qualitative comparison of world-space hand motion.} Green and orange distinguish the hands; blue indicates the head camera. GT denotes reference motion.}
\label{fig:qual_motion}
\end{figure*}

\section{Experiments}
\label{sec:experiments}
We evaluate world-space hand motion (Sec.~\ref{sec:motion_results}), multiview hand pose (Sec.~\ref{sec:multiview_results}), wrist-view hand pose (Sec.~\ref{sec:wrist_pose_results}), and contact (Sec.~\ref{sec:contact_results}), followed by ablations (Sec.~\ref{sec:ablation}).

\subsection{Evaluation setup}
\noindent\textbf{Multiview evaluation.} We evaluate on subject s05 of the ARCTIC p1 validation split, HO3D, and a subset of OakInk SP2 using matched hand crops. Subject s05 is excluded from both the synthetic motion sources and our real ARCTIC training data. HGGT and MVHT estimate hand pose without camera extrinsics; POEM-v2 uses HGGT-estimated cameras and released intrinsics. For WiLoR joint averaging, we rotate each view's root-relative joints into its predicted hand-local frame and average them. We use a shared 21-joint mesh regressor on ARCTIC and OakInk, and official hand-joint annotations on HO3D.

\noindent\textbf{Implementation.} We train MVHT's encoder and fusion layers while keeping its pretrained decoders fixed. Training samples combine synthetic data with ARCTIC, DexYCB~\cite{dexycb}, H2O~\cite{h2o}, HO3D, and OakInk. The same trained model handles all evaluated camera configurations. MVHT uses public WiLoR detections for head-and-wrist pose estimation on EgoWristReal; detector fine-tuning is evaluated separately in the supplementary material.

\noindent\textbf{World-space evaluation.} We run every method on each EgoWristReal clip and evaluate all annotated hand-times. We apply the same temporal interpolation to missing predictions for all methods. WA-MPJPE measures error after aligning the entire clip to the reference. W-MPJPE uses an alignment estimated from only the first two frames, following HaWoR~\cite{hawor}. Both use rigid SE(3) alignment. All methods use the same VGGT-$\Omega$ head trajectory, estimated from the three videos, except HaWoR and MINT, which estimate their own. Baseline hands are placed in world coordinates using their per-frame crop-camera predictions and the known intrinsics. References are multiview-fitted MANO hands. Camera-pose annotations are used only as evaluation references and are not provided as reconstruction inputs. Further evaluation details are in the supplementary material.

\noindent\textbf{Contact.} We evaluate contact at EgoWristReal hand-times for which all nearby objects have tracked poses, using reference hand crops and a 10\,mm contact-distance threshold. For the baselines, we apply the released HACO~\cite{haco} and HOPE~\cite{hope} models independently to each hand crop. We evaluate head-only predictions and averages of per-vertex probabilities across available views. We report F1 averaged over contact-positive images, following HACO, and pooled AP. We use HACO's released probability threshold of 0.52 for both HACO and our method, and 0.5 for HOPE.

\begin{figure*}[t]
\centering
\includegraphics[width=\textwidth]{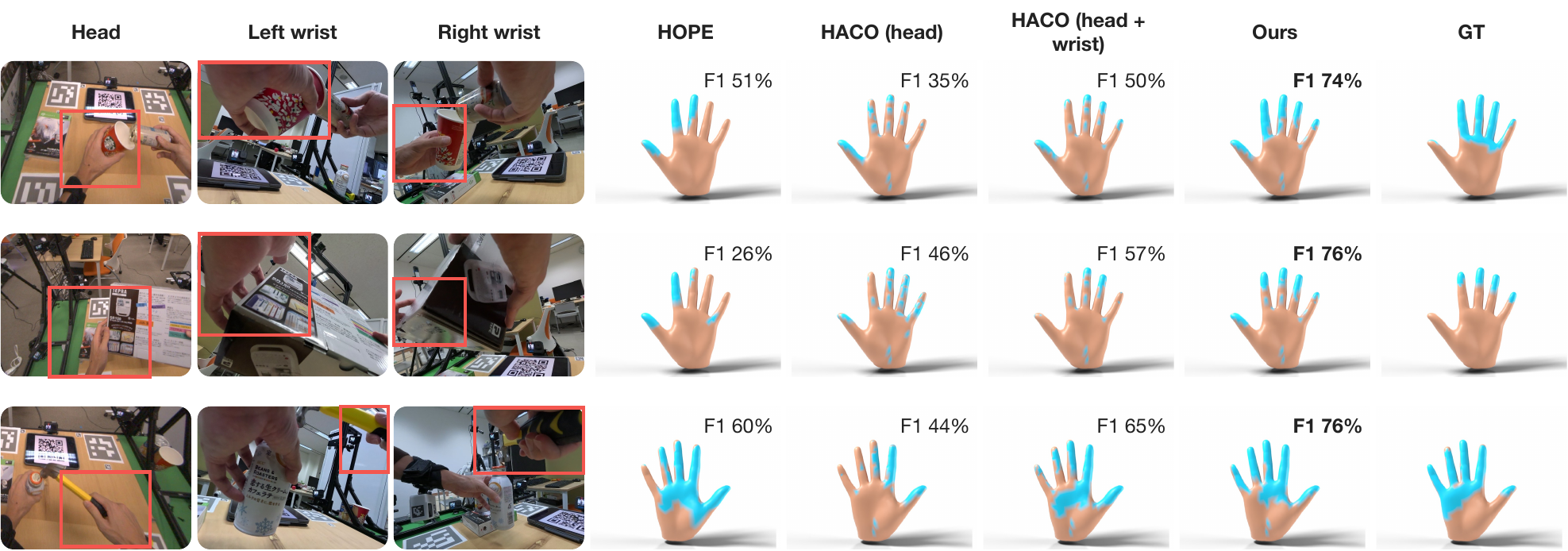}
\caption{\textbf{Qualitative comparison of contact estimation} on EgoWristReal. HACO (head + wrist) averages per-vertex probabilities across available views. Cyan indicates contact, shown on a canonical open hand (palm side); numbers show F1 (\%), with the best in bold. GT denotes reference contact. Red boxes indicate the target hand.}
\label{fig:qual_contact}
\end{figure*}

\subsection{Hand motion reconstruction}
\label{sec:motion_results}
Table~\ref{tab:layout_main} compares hand-motion reconstruction pipelines on EgoWristReal. Among these pipelines, \method{} achieves the lowest PA-MPJPE in every occlusion group and the lowest world-space errors. Its local-pose advantage over WiLoR + VGGT-$\Omega$ increases with head-view occlusion. Figure~\ref{fig:qual_motion} shows qualitative comparisons.

\subsection{Multiview hand pose estimation}
\label{sec:multiview_results}
To evaluate MVHT beyond head-and-wrist inputs, Table~\ref{tab:variable_view_real} compares multiview hand pose estimates on ARCTIC, HO3D, OakInk, and the fixed cameras of EgoWristReal. MVHT achieves the lowest PA-MPJPE in all eight settings. For EgoWristReal, reference meshes are fitted using all eleven fixed cameras, of which three or five are used as input. MVHT achieves lower PA-MPJPE with more input views on each evaluated dataset, using the same trained model without further adaptation. Figure~\ref{fig:qual_local_pose} shows qualitative results on EgoWristReal; results on the other datasets are in the supplementary material.

\begin{table}[!t]
\centering\footnotesize
\setlength{\tabcolsep}{3pt}
\caption{\textbf{Comparison of multiview hand pose estimation.} PA-MPJPE (mm, $\downarrow$).}
\label{tab:variable_view_real}
\label{tab:oakink_sp2_pilot}
\resizebox{\columnwidth}{!}{%
\begin{tabular}{@{}lcccccccc@{}}
\toprule
& \multicolumn{2}{c}{ARCTIC} & \multicolumn{2}{c}{HO3D} & \multicolumn{2}{c}{OakInk} & \multicolumn{2}{c}{EgoWristReal} \\
\cmidrule(lr){2-3}\cmidrule(lr){4-5}\cmidrule(lr){6-7}\cmidrule(lr){8-9}
Method / Views & 3 & 8 & 3 & 5 & 2 & 4 & 3 & 5 \\
\midrule
POEM-v2~\cite{poemv2} + HGGT & 13.64 & 14.12 & 9.82 & 11.51 & 6.15 & \underline{4.65} & 9.71 & 8.67 \\
WiLoR~\cite{wilor} (joint avg.) & \underline{6.52} & \underline{6.11} & \underline{6.27} & \underline{6.21} & \underline{5.29} & 4.85 & \underline{4.52} & \underline{4.06} \\
HGGT~\cite{hggt} & 6.85 & 6.20 & 7.96 & 8.25 & 6.05 & 5.43 & 5.65 & 4.99 \\
MVHT & \textbf{4.99} & \textbf{4.54} & \textbf{5.76} & \textbf{5.60} & \textbf{4.42} & \textbf{4.01} & \textbf{4.47} & \textbf{4.02} \\
\bottomrule
\end{tabular}}
\end{table}

\subsection{Wrist-view hand pose estimation}
\label{sec:wrist_pose_results}
We evaluate hand pose estimation from a single wrist camera on EgoWristReal (Table~\ref{tab:wrist_mono}). Same-arm and opposite-arm cameras are mounted on the target hand's arm and the other arm, respectively. MVHT improves over WiLoR for same-arm input and performs comparably for opposite-arm input.

Image truncation and grazing viewing angles limit single-wrist estimation, whereas fully framed opposite-arm views can match head-view accuracy. Combining head and both wrist inputs improves accuracy over either head-only or wrist-only estimation. Further analyses of framing, viewing angle, and detection coverage are provided in the supplementary material.

\begin{table}[!t]
\centering\footnotesize
\setlength{\tabcolsep}{3pt}
\caption{\textbf{Hand pose from wrist and head images} on EgoWristReal (PA-MPJPE, mm, $\downarrow$). Each subset contains matched hand-times for the indicated wrist camera and the head camera. Same-arm and opposite-arm are defined relative to the target hand. Best single-view results are bold.}
\label{tab:wrist_mono}
\label{tab:supp_wrist_mono}
\begin{tabular*}{\columnwidth}{@{}l@{\extracolsep{\fill}}cccc@{}}
\toprule
 & \multicolumn{2}{c}{Same-arm subset} & \multicolumn{2}{c}{Opposite-arm subset} \\
\cmidrule(lr){2-3}\cmidrule(lr){4-5}
Method & Wrist & Head & Wrist & Head \\
\midrule
HaMeR~\cite{hamer} & 10.28 & 9.56 & 8.99 & 9.74 \\
WiLoR~\cite{wilor} & 8.65 & 6.80 & \textbf{8.39} & 6.94 \\
MVHT & \textbf{7.51} & \textbf{6.64} & 8.47 & \textbf{6.77} \\
\midrule
MVHT (3 views) & \multicolumn{2}{c}{5.48} & \multicolumn{2}{c}{5.86} \\
\bottomrule
\end{tabular*}
\end{table}

\subsection{Contact estimation}
\label{sec:contact_results}
Table~\ref{tab:public_haco_contact} compares head-only and head-and-wrist contact estimation. Probability averaging improves AP but not consistently F1. Our method achieves the highest overall F1 and AP, with further gains from wrist observations. Figure~\ref{fig:qual_contact} shows qualitative comparisons.

\begin{table}[!t]
\centering\footnotesize
\setlength{\tabcolsep}{2pt}
\caption{\textbf{Contact estimation} on EgoWristReal (\%, $\uparrow$). F1 is also reported by head-view occlusion; Low / Medium / High denote 0--5 / 6--10 / 11--21 of the 21 joints hidden in the head view.}
\label{tab:public_haco_contact}
\begin{tabular*}{\columnwidth}{@{}l@{\extracolsep{\fill}}ccrrrrr@{}}
\toprule
 & & & \multicolumn{4}{c}{F1} & \\
\cmidrule(lr){4-7}
Method & Head & Wrist & Low & Med. & High & All & AP \\
\midrule
\multirow{2}{*}{HACO~\cite{haco}} & \datasetYes & & 50.5 & 61.3 & 59.7 & 59.4 & 52.9 \\
 & \datasetYes & \datasetYes & 51.4 & 63.1 & 63.8 & 61.7 & 58.1 \\
\multirow{2}{*}{HOPE~\cite{hope}} & \datasetYes & & 38.2 & 51.1 & 49.8 & 49.0 & 57.1 \\
 & \datasetYes & \datasetYes & 36.8 & 50.0 & 48.8 & 47.8 & 60.8 \\
\midrule
\multirow{2}{*}{Ours} & \datasetYes & & \underline{53.4} & \underline{65.9} & \underline{66.2} & \underline{64.3} & \underline{70.1} \\
 & \datasetYes & \datasetYes & \textbf{54.6} & \textbf{66.8} & \textbf{68.5} & \textbf{65.7} & \textbf{72.7} \\
\bottomrule
\end{tabular*}
\end{table}

\subsection{Ablation Study}
\label{sec:ablation}
\paragraph{Wrist inputs and geometric refinement.}
To distinguish the contributions of wrist observations, geometric optimization, and the attachment constraint, we vary these components in Table~\ref{tab:unified_ablation}. We first compare head-only and head-and-wrist inputs without optimization, then enable optimization with and without the attachment constraint. Wrist inputs improve local pose accuracy before optimization. Geometric optimization mainly improves world-space hand placement, especially with wrist observations. Local articulation stays fixed. With wrist inputs, more frames receive direct predictions (88.6\% to 99.2\%), leaving fewer frames to interpolate and explaining the small change in PA-MPJPE. The attachment constraint further reduces both world-space errors.

\begin{table}[!t]
\centering\footnotesize
\setlength{\tabcolsep}{2pt}
\caption{\textbf{Ablation of wrist inputs and geometric optimization.} Errors (mm, $\downarrow$). Opt. denotes geometric optimization; Attachment denotes the wrist-camera attachment constraint.}
\label{tab:unified_ablation}
\label{tab:handweave_input_ablation}
\label{tab:full_pipeline_ablation}
\begin{tabular*}{\columnwidth}{@{}lcc@{\extracolsep{\fill}}rrr@{}}
\toprule
Input & Opt. & Attachment & PA-MPJPE & WA-MPJPE & W-MPJPE \\
\midrule
Head & \datasetNo & \datasetNo & 6.98 & 93.50 & 136.43 \\
Head & \datasetYes & \datasetNo & 6.98 & 90.97 & 135.98 \\
Head + Wrist & \datasetNo & \datasetNo & 5.95 & 93.95 & 136.87 \\
Head + Wrist & \datasetYes & \datasetNo & 5.89 & 68.64 & 107.51 \\
Head + Wrist & \datasetYes & \datasetYes & \textbf{5.88} & \textbf{54.37} & \textbf{84.10} \\
\bottomrule
\end{tabular*}
\end{table}

\paragraph{Synthetic training data.}
Table~\ref{tab:synth_ablation} assesses EgoWristSynth by comparing models trained with and without synthetic data, using identical initialization, schedules, and real data sources. Without geometric refinement, synthetic supervision improves PA-MPJPE for both input settings.

\begin{table}[!t]
\centering\footnotesize
\setlength{\tabcolsep}{2pt}
\caption{\textbf{Effect of synthetic training data} on MVHT, evaluated on EgoWristReal (PA-MPJPE, mm, $\downarrow$). Both models are evaluated without geometric refinement.}
\label{tab:synth_ablation}
\begin{tabular*}{\columnwidth}{@{}l@{\extracolsep{\fill}}cc@{}}
\toprule
Training data & Head & Head + Wrist \\
\midrule
Real only & 7.19 & 6.27 \\
Real + EgoWristSynth (ours) & \textbf{6.98} & \textbf{5.95} \\
\bottomrule
\end{tabular*}

\end{table}

\section{Conclusion}
We presented EgoWrist, a framework for reconstructing world-space hand motion and estimating dense hand--object contact from synchronized head and wrist videos. EgoWristSynth provides motion-capture-based supervision for training, while EgoWristReal enables evaluation on bare-hand manipulation with annotations obtained from independent external cameras. MVHT builds on a pretrained single-view prior to fuse a variable number of views, and attachment-constrained refinement recovers world-space motion. Our experiments demonstrate the benefits of complementary wrist observations and multiview fusion, establishing a foundation for reconstructing hand interaction from head-and-wrist recordings.

Despite these gains, the method assumes synchronized videos, and refinement cannot fully compensate for errors in the initial camera trajectories. Wrist views suffer from truncation, grazing angles, and object occlusion, and fingers hidden in all views are inferred from learned priors. Pose and contact predictions also depend on accurate hand crops, as detection errors may remove informative hand regions. We neither estimate object poses nor use predicted contact to constrain refinement, so penetration-free hand--object configurations are not guaranteed. Joint hand--object reconstruction with contact constraints remains an important direction for future work.

\section*{LLM Usage Statement}
OpenAI ChatGPT was used to refine the writing. Anthropic Claude assisted with code development, experimental analysis, and data preparation. The authors reviewed and verified all AI-assisted outputs and take full responsibility for the methods, experiments, results, and claims presented in this paper.

{\small
\bibliographystyle{ieeenat_fullname}
\bibliography{tables_references}

\begin{thebibliography}{58}
\providecommand{\natexlab}[1]{#1}
\providecommand{\url}[1]{\texttt{#1}}
\expandafter\ifx\csname urlstyle\endcsname\relax
  \providecommand{\doi}[1]{doi: #1}\else
  \providecommand{\doi}{doi: \begingroup \urlstyle{rm}\Url}\fi

\bibitem[{April Robotics}(2026)]{aprilglove}
{April Robotics}.
\newblock April glove.
\newblock \url{https://huggingface.co/datasets/aprilrobotics/april-glove},
  2026.

\bibitem[Banerjee et~al.(2025)Banerjee, Shkodrani, Moulon, Hampali, Han, Zhang,
  Zhang, Fountain, Miller, Basol, Newcombe, Wang, Engel, and Hodan]{hot3d}
Prithviraj Banerjee, Sindi Shkodrani, Pierre Moulon, Shreyas Hampali, Shangchen
  Han, Fan Zhang, Linguang Zhang, Jade Fountain, Edward Miller, Selen Basol,
  Richard Newcombe, Robert Wang, Jakob~Julian Engel, and Tomas Hodan.
\newblock {HOT3D}: Hand and object tracking in {3D} from egocentric multi-view
  videos.
\newblock In \emph{IEEE/CVF Conference on Computer Vision and Pattern
  Recognition}, 2025.

\bibitem[Burges et~al.(2005)Burges, Shaked, Renshaw, Lazier, Deeds, Hamilton,
  and Hullender]{ranknet}
Chris Burges, Tal Shaked, Erin Renshaw, Ari Lazier, Matt Deeds, Nicole
  Hamilton, and Greg Hullender.
\newblock Learning to rank using gradient descent.
\newblock In \emph{International Conference on Machine Learning}, 2005.

\bibitem[Chao et~al.(2021)Chao, Yang, Xiang, Molchanov, Handa, Tremblay,
  Narang, Van~Wyk, Iqbal, Birchfield, Kautz, and Fox]{dexycb}
Yu-Wei Chao, Wei Yang, Yu Xiang, Pavlo Molchanov, Ankur Handa, Jonathan
  Tremblay, Yashraj~S. Narang, Karl Van~Wyk, Umar Iqbal, Stan Birchfield, Jan
  Kautz, and Dieter Fox.
\newblock {DexYCB}: A benchmark for capturing hand grasping of objects.
\newblock In \emph{IEEE/CVF Conference on Computer Vision and Pattern
  Recognition}, 2021.

\bibitem[DeTone et~al.(2026)DeTone, Bogo, Le, Frost, Straub, Siddiqui, Ye,
  Engel, Newcombe, and Ma]{nymeriaplus}
Daniel DeTone, Federica Bogo, Eric-Tuan Le, Duncan Frost, Julian Straub, Yawar
  Siddiqui, Yuting Ye, Jakob Engel, Richard Newcombe, and Lingni Ma.
\newblock {NymeriaPlus}: Enriching nymeria dataset with additional annotations
  and data, 2026.

\bibitem[Engelbracht et~al.(2026)Engelbracht, Zurbr{\"u}gg, Wohlrapp,
  B{\"u}chner, Valada, Pollefeys, Blum, and Bauer]{hoi2026}
Tim Engelbracht, Ren{\'e} Zurbr{\"u}gg, Matteo Wohlrapp, Martin B{\"u}chner,
  Abhinav Valada, Marc Pollefeys, Hermann Blum, and Zuria Bauer.
\newblock Hoi! - a multimodal dataset for force-grounded, cross-view
  articulated manipulation.
\newblock In \emph{IEEE/CVF Conference on Computer Vision and Pattern
  Recognition}, pages 8880--8890, 2026.

\bibitem[Fan et~al.(2023)Fan, Taheri, Tzionas, Kocabas, Kaufmann, Black, and
  Hilliges]{arctic}
Zicong Fan, Omid Taheri, Dimitrios Tzionas, Muhammed Kocabas, Manuel Kaufmann,
  Michael~J. Black, and Otmar Hilliges.
\newblock {ARCTIC}: A dataset for dexterous bimanual hand-object manipulation.
\newblock In \emph{IEEE/CVF Conference on Computer Vision and Pattern
  Recognition}, 2023.

\bibitem[Fan et~al.(2024)Fan, Ohkawa, Yang, Lin, Zhou, Zhou, Liang, Gao, Zhang,
  Zhang, Li, Liu, Lu, Abou~Zeid, Leibe, On, Baek, Prakash, Gupta, He, Sato,
  Hilliges, Chang, and Yao]{egohandbench}
Zicong Fan, Takehiko Ohkawa, Linlin Yang, Nie Lin, Zhishan Zhou, Shihao Zhou,
  Jiajun Liang, Zhong Gao, Xuanyang Zhang, Xue Zhang, Fei Li, Zheng Liu, Feng
  Lu, Karim Abou~Zeid, Bastian Leibe, Jeongwan On, Seungryul Baek, Aditya
  Prakash, Saurabh Gupta, Kun He, Yoichi Sato, Otmar Hilliges, Hyung~Jin Chang,
  and Angela Yao.
\newblock Benchmarks and challenges in pose estimation for egocentric hand
  interactions with objects.
\newblock In \emph{European Conference on Computer Vision}, 2024.

\bibitem[Gao et~al.(2022)Gao, Xiu, Li, Yang, Wang, Zhang, Zhang, Lu, and
  Tan]{dart}
Daiheng Gao, Yuliang Xiu, Kailin Li, Lixin Yang, Feng Wang, Peng Zhang, Bang
  Zhang, Cewu Lu, and Ping Tan.
\newblock {DART}: Articulated hand model with diverse accessories and rich
  textures.
\newblock In \emph{Advances in Neural Information Processing Systems}, 2022.

\bibitem[Grauman et~al.(2024)]{egoexo4d}
Kristen Grauman et~al.
\newblock {Ego-Exo4D}: Understanding skilled human activity from first- and
  third-person perspectives.
\newblock In \emph{IEEE/CVF Conference on Computer Vision and Pattern
  Recognition}, 2024.

\bibitem[Hampali et~al.(2020)Hampali, Rad, Oberweger, and Lepetit]{ho3d}
Shreyas Hampali, Mahdi Rad, Markus Oberweger, and Vincent Lepetit.
\newblock {HOnnotate}: A method for {3D} annotation of hand and object poses.
\newblock In \emph{IEEE/CVF Conference on Computer Vision and Pattern
  Recognition}, 2020.

\bibitem[Han et~al.(2022)Han, Wu, Zhang, Liu, Zhang, Wang, Si, Zhang, Cai,
  Hodan, Cabezas, Tran, Akbay, Yu, Keskin, and Wang]{umetrack}
Shangchen Han, Po-Chen Wu, Yubo Zhang, Beibei Liu, Linguang Zhang, Zheng Wang,
  Weiguang Si, Peizhao Zhang, Yujun Cai, Tomas Hodan, Randi Cabezas, Luan Tran,
  Muzaffer Akbay, Tsz-Ho Yu, Cem Keskin, and Robert Wang.
\newblock {UmeTrack}: Unified multi-view end-to-end hand tracking for {VR}.
\newblock In \emph{SIGGRAPH Asia Conference Papers}, 2022.

\bibitem[Hara et~al.(2026)Hara, Hatano, Yanagi, Hashimoto, Yagi, and
  Isogawa]{handvisibility}
Ryosei Hara, Masashi Hatano, Rintaro Yanagi, Atsushi Hashimoto, Takuma Yagi,
  and Mariko Isogawa.
\newblock Hand visibility detector: Per-keypoint visibility estimation for
  hands.
\newblock \emph{arXiv preprint arXiv:2608.11574}, 2026.

\bibitem[Hollidt et~al.(2024)Hollidt, Streli, Jiang, Haghighi, Qian, Liu, and
  Holz]{egosim}
Dominik Hollidt, Paul Streli, Jiaxi Jiang, Yasaman Haghighi, Changlin Qian,
  Xintong Liu, and Christian Holz.
\newblock {EgoSim}: An egocentric multi-view simulator and real dataset for
  body-worn cameras during motion and activity.
\newblock In \emph{Advances in Neural Information Processing Systems}, pages
  106607--106627, 2024.

\bibitem[Hoque et~al.(2025)Hoque, Huang, Yoon, Sivapurapu, and Zhang]{egodex}
Ryan Hoque, Peide Huang, David~J. Yoon, Mouli Sivapurapu, and Jian Zhang.
\newblock {EgoDex}: Learning dexterous manipulation from large-scale egocentric
  video, 2025.

\bibitem[{Humaid Tech Inc.}(2026)]{egoviz120}
{Humaid Tech Inc.}
\newblock {EgoViz-120}: 120 hours of synchronized real-world egocentric data.
\newblock \url{https://huggingface.co/datasets/humaidtech/EgoViz-120}, 2026.

\bibitem[Ilic et~al.(2026)Ilic, Schuchert, Jiang, and Holz]{egophi}
Andela Ilic, Rachel Schuchert, Yijing Jiang, and Christian Holz.
\newblock {EgoPHI}: Estimating 3d hand-object contact and force from egocentric
  vision.
\newblock In \emph{European Conference on Computer Vision}, 2026.

\bibitem[Jeon et~al.(2026)Jeon, Kim, and Joo]{hope}
Subin Jeon, Byungjun Kim, and Hanbyul Joo.
\newblock {HOPE}: Hand-object pressure estimation from monocular videos.
\newblock In \emph{Advances in Neural Information Processing Systems
  (NeurIPS)}, 2026.

\bibitem[Jung and Lee(2025)]{haco}
Daniel~Sungho Jung and Kyoung~Mu Lee.
\newblock Learning dense hand contact estimation from imbalanced data.
\newblock In \emph{Advances in Neural Information Processing Systems}, 2025.

\bibitem[Kwon et~al.(2021)Kwon, Tekin, Stuhmer, Bogo, and Pollefeys]{h2o}
Taein Kwon, Bugra Tekin, Jan Stuhmer, Federica Bogo, and Marc Pollefeys.
\newblock {H2O}: Two hands manipulating objects for first person interaction
  recognition.
\newblock In \emph{IEEE/CVF International Conference on Computer Vision}, 2021.

\bibitem[Li et~al.(2026)Li, Wang, Yang, et~al.]{touchscale}
Dayou Li, Hao Wang, Qianqian Yang, et~al.
\newblock {TouchScale}: 500 hours of human vision and touch for visual-tactile
  learning, 2026.

\bibitem[{LightwheelAI}(2026)]{egosuite}
{LightwheelAI}.
\newblock {EgoSuite-Open100K}: {LightwheelAI/EgoPro}.
\newblock \url{https://huggingface.co/datasets/LightwheelAI/EgoPro}, 2026.

\bibitem[Lin et~al.(2026{\natexlab{a}})Lin, Zhang, Li, Jing, Yan, Wang, Liu,
  and Zhang]{omnihands}
Dixuan Lin, Yuxiang Zhang, Mengcheng Li, Wei Jing, Qi Yan, Qianying Wang, Yebin
  Liu, and Hongwen Zhang.
\newblock {OmniHands}: Robust motion capture of interactive hands via a
  versatile transformer.
\newblock \emph{ACM Transactions on Graphics}, 2026{\natexlab{a}}.

\bibitem[Lin et~al.(2026{\natexlab{b}})Lin, Ohkawa, Chen, Wen, Li, Huang, Zhu,
  Bao, Li, Cai, Ma, Xu, and Sato]{simdex}
Nie Lin, Takehiko Ohkawa, Sijin Chen, Ruoshi Wen, Zhuohang Li, Liqun Huang,
  Zhengming Zhu, Yiming Bao, Yunfei Li, Minjie Cai, Xiao Ma, Wei Xu, and Yoichi
  Sato.
\newblock {SiMDex}: Mining similar egocentric videos for cross-embodiment
  dexterous manipulation.
\newblock \emph{arXiv preprint arXiv:2608.04196}, 2026{\natexlab{b}}.

\bibitem[Liu et~al.(2024{\natexlab{a}})Liu, Ohkawa, Zhang, and Sato]{s2dhand}
Ruicong Liu, Takehiko Ohkawa, Mingfang Zhang, and Yoichi Sato.
\newblock Single-to-dual-view adaptation for egocentric 3d hand pose
  estimation.
\newblock In \emph{IEEE/CVF Conference on Computer Vision and Pattern
  Recognition}, pages 677--686, 2024{\natexlab{a}}.

\bibitem[Liu et~al.(2024{\natexlab{b}})Liu, Yang, Si, Liu, Li, Zhang, Liu, and
  Yi]{taco}
Yun Liu, Haolin Yang, Xu Si, Ling Liu, Zipeng Li, Yuxiang Zhang, Yebin Liu, and
  Li Yi.
\newblock {TACO}: Benchmarking generalizable bimanual tool-action-object
  understanding.
\newblock In \emph{IEEE/CVF Conference on Computer Vision and Pattern
  Recognition}, 2024{\natexlab{b}}.

\bibitem[Liu et~al.(2026)Liu, Long, Habermann, Yang, Lin, Liu, Ma, and
  Liu]{hggt}
Yumeng Liu, Xiao-Xiao Long, Marc Habermann, Xuanze Yang, Cheng Lin, Yuan Liu,
  Yuexin Ma, and Ligang Liu.
\newblock {HGGT}: Robust and flexible 3d hand mesh reconstruction from
  uncalibrated images.
\newblock \emph{arXiv preprint arXiv:2603.23997}, 2026.

\bibitem[Millerdurai et~al.(2026)Millerdurai, Wang, Xie, Golyanik, Stricker,
  and Pagani]{egoforce}
Christen Millerdurai, Shaoxiang Wang, Yaxu Xie, Vladislav Golyanik, Didier
  Stricker, and Alain Pagani.
\newblock {EgoForce}: Forearm-guided camera-space {3D} hand pose from a
  monocular egocentric camera.
\newblock In \emph{SIGGRAPH Conference Papers}, 2026.

\bibitem[Milletari et~al.(2016)Milletari, Navab, and Ahmadi]{vnet}
Fausto Milletari, Nassir Navab, and Seyed-Ahmad Ahmadi.
\newblock {V-Net}: Fully convolutional neural networks for volumetric medical
  image segmentation.
\newblock In \emph{International Conference on 3D Vision}, 2016.

\bibitem[Ohkawa et~al.(2023{\natexlab{a}})Ohkawa, Furuta, and
  Sato]{hand3dsurvey}
Takehiko Ohkawa, Ryosuke Furuta, and Yoichi Sato.
\newblock Efficient annotation and learning for {3D} hand pose estimation: A
  survey.
\newblock \emph{International Journal of Computer Vision}, 131\penalty0
  (12):\penalty0 3193--3206, 2023{\natexlab{a}}.

\bibitem[Ohkawa et~al.(2023{\natexlab{b}})Ohkawa, He, Sener, Hodan, Tran, and
  Keskin]{assemblyhands}
Takehiko Ohkawa, Kun He, Fadime Sener, Tomas Hodan, Luan Tran, and Cem Keskin.
\newblock {AssemblyHands}: Towards egocentric activity understanding via 3d
  hand pose estimation.
\newblock In \emph{IEEE/CVF Conference on Computer Vision and Pattern
  Recognition}, pages 12999--13008, 2023{\natexlab{b}}.

\bibitem[Ohnishi et~al.(2016)Ohnishi, Kanehira, Kanezaki, and Harada]{miladl}
Katsunori Ohnishi, Atsushi Kanehira, Asako Kanezaki, and Tatsuya Harada.
\newblock Recognizing activities of daily living with a wrist-mounted camera.
\newblock In \emph{IEEE Conference on Computer Vision and Pattern Recognition},
  2016.

\bibitem[Pavlakos et~al.(2019)Pavlakos, Choutas, Ghorbani, Bolkart, Osman,
  Tzionas, and Black]{smplifyx}
Georgios Pavlakos, Vasileios Choutas, Nima Ghorbani, Timo Bolkart, Ahmed A.~A.
  Osman, Dimitrios Tzionas, and Michael~J. Black.
\newblock Expressive body capture: {3D} hands, face, and body from a single
  image.
\newblock In \emph{IEEE/CVF Conference on Computer Vision and Pattern
  Recognition}, 2019.

\bibitem[Pavlakos et~al.(2024)Pavlakos, Shan, Radosavovic, Kanazawa, Fouhey,
  and Malik]{hamer}
Georgios Pavlakos, Dandan Shan, Ilija Radosavovic, Angjoo Kanazawa, David
  Fouhey, and Jitendra Malik.
\newblock Reconstructing hands in 3d with transformers.
\newblock In \emph{IEEE/CVF Conference on Computer Vision and Pattern
  Recognition}, 2024.

\bibitem[Potamias et~al.(2025)Potamias, Zhang, Deng, and Zafeiriou]{wilor}
Rolandos~Alexandros Potamias, Jinglei Zhang, Jiankang Deng, and Stefanos
  Zafeiriou.
\newblock {WiLoR}: End-to-end 3d hand localization and reconstruction
  in-the-wild.
\newblock In \emph{IEEE/CVF Conference on Computer Vision and Pattern
  Recognition}, 2025.

\bibitem[Raistrick et~al.(2024)Raistrick, Mei, Kayan, Yan, Zuo, Han, Wen,
  Parakh, Alexandropoulos, Lipson, Ma, and Deng]{infinigenindoors}
Alexander Raistrick, Lingjie Mei, Karhan Kayan, David Yan, Yiming Zuo, Beining
  Han, Hongyu Wen, Meenal Parakh, Stamatis Alexandropoulos, Lahav Lipson, Zeyu
  Ma, and Jia Deng.
\newblock {Infinigen Indoors}: Photorealistic indoor scenes using procedural
  generation.
\newblock In \emph{IEEE/CVF Conference on Computer Vision and Pattern
  Recognition}, 2024.

\bibitem[Ravi et~al.(2025)Ravi, Gabeur, Hu, Hu, Ryali, Ma, Khedr, R{\"a}dle,
  Rolland, Gustafson, Mintun, Pan, Alwala, Carion, Wu, Girshick, Doll{\'a}r,
  and Feichtenhofer]{sam2}
Nikhila Ravi, Valentin Gabeur, Yuan-Ting Hu, Ronghang Hu, Chaitanya Ryali,
  Tengyu Ma, Haitham Khedr, Roman R{\"a}dle, Chloe Rolland, Laura Gustafson,
  Eric Mintun, Junting Pan, Kalyan~Vasudev Alwala, Nicolas Carion, Chao-Yuan
  Wu, Ross Girshick, Piotr Doll{\'a}r, and Christoph Feichtenhofer.
\newblock {SAM} 2: Segment anything in images and videos.
\newblock In \emph{International Conference on Learning Representations}, 2025.

\bibitem[Rim et~al.(2026)Rim, Harris, Copple, Han, Xie, Shugurov, An, Wen,
  Wong, Hodan, and He]{show3d}
Patrick Rim, Kevin Harris, Braden Copple, Shangchen Han, Xu Xie, Ivan Shugurov,
  Sizhe An, He Wen, Alex Wong, Tomas Hodan, and Kun He.
\newblock {SHOW3D}: Capturing scenes of 3d hands and objects in the wild.
\newblock In \emph{IEEE/CVF Conference on Computer Vision and Pattern
  Recognition}, 2026.

\bibitem[Romero et~al.(2017)Romero, Tzionas, and Black]{mano}
Javier Romero, Dimitrios Tzionas, and Michael~J. Black.
\newblock Embodied hands: Modeling and capturing hands and bodies together.
\newblock \emph{ACM Transactions on Graphics (Proceedings of SIGGRAPH Asia)},
  2017.

\bibitem[Sahinkaya(2026)]{objectscanner}
Burak Sahinkaya.
\newblock {ObjectScanner}.
\newblock \url{https://github.com/burakSahinkaya/ObjectScanner}, 2026.

\bibitem[Suzuki et~al.(2026)Suzuki, Ikehata, Ohkawa, Sato, and Kurita]{dewhand}
Naru Suzuki, Satoshi Ikehata, Takehiko Ohkawa, Yoichi Sato, and Shuhei Kurita.
\newblock {DewHand}: Direct metric world-space hand motion reconstruction from
  egocentric videos.
\newblock \emph{arXiv preprint arXiv:2610.29936}, 2026.

\bibitem[Szot et~al.(2021)Szot, Clegg, Undersander, Wijmans, Zhao, Turner,
  Maestre, Mukadam, Chaplot, Maksymets, Gokaslan, Vondrus, Dharur, Meier,
  Galuba, Chang, Kira, Koltun, Malik, Savva, and Batra]{replicacad}
Andrew Szot, Alex Clegg, Eric Undersander, Erik Wijmans, Yili Zhao, John
  Turner, Noah Maestre, Mustafa Mukadam, Devendra Chaplot, Oleksandr Maksymets,
  Aaron Gokaslan, Vladimir Vondrus, Sameer Dharur, Franziska Meier, Wojciech
  Galuba, Angel Chang, Zsolt Kira, Vladlen Koltun, Jitendra Malik, Manolis
  Savva, and Dhruv Batra.
\newblock {Habitat 2.0}: Training home assistants to rearrange their habitat.
\newblock In \emph{Advances in Neural Information Processing Systems}, 2021.

\bibitem[Tesch et~al.(2025)Tesch, Becherini, Achar, Yiannakidis, Kocabas,
  Patel, and Black]{bedlam2}
Joachim Tesch, Giorgio Becherini, Prerana Achar, Anastasios Yiannakidis,
  Muhammed Kocabas, Priyanka Patel, and Michael~J. Black.
\newblock {BEDLAM2.0}: Synthetic humans and cameras in motion.
\newblock In \emph{Advances in Neural Information Processing Systems, Datasets
  and Benchmarks Track}, 2025.

\bibitem[Wang et~al.(2025{\natexlab{a}})Wang, Chen, Karaev, Vedaldi, Rupprecht,
  and Novotny]{vggt}
Jianyuan Wang, Minghao Chen, Nikita Karaev, Andrea Vedaldi, Christian
  Rupprecht, and David Novotny.
\newblock {VGGT}: Visual geometry grounded transformer.
\newblock In \emph{IEEE/CVF Conference on Computer Vision and Pattern
  Recognition}, pages 5294--5306, 2025{\natexlab{a}}.

\bibitem[Wang et~al.(2025{\natexlab{b}})Wang, Zhang, Chao, Wen, Guo, and
  Xiang]{hocap}
Jikai Wang, Qifan Zhang, Yu-Wei Chao, Bowen Wen, Xiaohu Guo, and Yu Xiang.
\newblock {HO}-cap: A capture system and dataset for 3d reconstruction and pose
  tracking of hand-object interaction.
\newblock In \emph{Advances in Neural Information Processing Systems, Datasets
  and Benchmarks Track}, 2025{\natexlab{b}}.

\bibitem[Wang et~al.(2026)Wang, Chen, Zhang, Karaev, Sch{\"o}nberger, Labatut,
  Bojanowski, Novotny, Vedaldi, and Rupprecht]{vggtomega}
Jianyuan Wang, Minghao Chen, Shangzhan Zhang, Nikita Karaev, Johannes
  Sch{\"o}nberger, Patrick Labatut, Piotr Bojanowski, David Novotny, Andrea
  Vedaldi, and Christian Rupprecht.
\newblock {VGGT-$\Omega$}.
\newblock In \emph{IEEE/CVF Conference on Computer Vision and Pattern
  Recognition}, 2026.

\bibitem[Xi et~al.(2026)Xi, Ao, Wang, Gao, Zhang, Feng, and Zhou]{wristpp}
Ziheng Xi, Zihang Ao, Yitao Wang, Mingze Gao, Wanmei Zhang, Jianjiang Feng, and
  Jie Zhou.
\newblock {WristP2}: A wrist-worn system for hand pose and pressure estimation.
\newblock In \emph{ACM CHI Conference on Human Factors in Computing Systems},
  2026.

\bibitem[Xu et~al.(2026)Xu, Duan, Gu, Shen, Xu, and Yue]{handflow}
Mingxi Xu, Bowen Duan, Yi Gu, Zhengyang Shen, Renjing Xu, and Yutao Yue.
\newblock Handflow: Fully generative 4d hand recovery with flow matching, 2026.

\bibitem[Yang et~al.(2022)Yang, Li, Zhan, Wu, Xu, Liu, and Lu]{oakink}
Lixin Yang, Kailin Li, Xinyu Zhan, Fei Wu, Anran Xu, Liu Liu, and Cewu Lu.
\newblock {OakInk}: A large-scale knowledge repository for understanding
  hand-object interaction.
\newblock In \emph{IEEE/CVF Conference on Computer Vision and Pattern
  Recognition}, 2022.

\bibitem[Yang et~al.(2025)Yang, Zhong, Zhu, Zhan, Kong, Xu, and Lu]{poemv2}
Lixin Yang, Licheng Zhong, Pengxiang Zhu, Xinyu Zhan, Junxiao Kong, Jian Xu,
  and Cewu Lu.
\newblock Multi-view hand reconstruction with a point-embedded transformer.
\newblock \emph{IEEE Transactions on Pattern Analysis and Machine
  Intelligence}, 2025.

\bibitem[Yi et~al.(2025)Yi, Ye, Zheng, Li, M{\"u}ller, Pavlakos, Ma, Malik, and
  Kanazawa]{egoallo}
Brent Yi, Vickie Ye, Maya Zheng, Yunqi Li, Lea M{\"u}ller, Georgios Pavlakos,
  Yi Ma, Jitendra Malik, and Angjoo Kanazawa.
\newblock Estimating body and hand motion in an ego-sensed world.
\newblock In \emph{IEEE/CVF Conference on Computer Vision and Pattern
  Recognition}, pages 7072--7084, 2025.

\bibitem[Zeng et~al.(2026)Zeng, Yao, Zhang, Yang, Potamias, and
  Zuo]{stablehand}
Huajian Zeng, Chaohua Yao, Yuantai Zhang, Jiaqi Yang, Rolandos~Alexandros
  Potamias, and Xingxing Zuo.
\newblock {StableHand}: Quality-aware flow matching for world-space dual-hand
  motion estimation from egocentric video.
\newblock In \emph{Advances in Neural Information Processing Systems}, 2026.

\bibitem[Zhan et~al.(2024)Zhan, Yang, Zhao, Mao, Xu, Lin, Li, and Lu]{oakink2}
Xinyu Zhan, Lixin Yang, Yifei Zhao, Kangrui Mao, Hanlin Xu, Zenan Lin, Kailin
  Li, and Cewu Lu.
\newblock {OakInk} 2: A dataset of bimanual hands-object manipulation in
  complex task completion.
\newblock In \emph{IEEE/CVF Conference on Computer Vision and Pattern
  Recognition}, 2024.

\bibitem[Zhang et~al.(2020)Zhang, Bazarevsky, Vakunov, Tkachenka, Sung, Chang,
  and Grundmann]{mediapipe}
Fan Zhang, Valentin Bazarevsky, Andrey Vakunov, Andrei Tkachenka, George Sung,
  Chuo-Ling Chang, and Matthias Grundmann.
\newblock {MediaPipe} hands: On-device real-time hand tracking.
\newblock \emph{arXiv preprint arXiv:2006.10214}, 2020.

\bibitem[Zhang et~al.(2025)Zhang, Deng, Ma, and Potamias]{hawor}
Jinglei Zhang, Jiankang Deng, Chao Ma, and Rolandos~Alexandros Potamias.
\newblock {HaWoR}: World-space hand motion reconstruction from egocentric
  videos.
\newblock In \emph{IEEE/CVF Conference on Computer Vision and Pattern
  Recognition}, 2025.

\bibitem[Zheng et~al.(2026)]{egoscale}
Ruijie Zheng et~al.
\newblock {EgoScale}: Scaling dexterous manipulation with diverse egocentric
  human data.
\newblock \emph{arXiv preprint arXiv:2602.16710}, 2026.

\bibitem[Zhou et~al.(2026)]{egotouch}
Jianyi Zhou et~al.
\newblock {TouchAnything}: A dataset and framework for bimanual tactile
  estimation from egocentric video.
\newblock \emph{arXiv preprint arXiv:2605.13083}, 2026.

\bibitem[Zhu et~al.(2026)Zhu, Cai, Wang, Yang, Liu, Chen, and He]{mint}
Zijie Zhu, Weiren Cai, Yizhou Wang, Zhenjie Yang, Yide Liu, Jiahao Chen, and
  Guanqi He.
\newblock {MINT}: A unified model for world-space camera and hand motion
  estimation from scalable egocentric pipeline supervision, 2026.

\end{thebibliography}
}
\clearpage
\appendix
\setcounter{figure}{0}
\setcounter{table}{0}
\setcounter{equation}{0}
\renewcommand{\thefigure}{A\arabic{figure}}
\renewcommand{\thetable}{A\arabic{table}}
\renewcommand{\theequation}{A\arabic{equation}}
\renewcommand{\theHfigure}{appendix.\arabic{figure}}
\renewcommand{\theHtable}{appendix.\arabic{table}}
\renewcommand{\theHequation}{appendix.\arabic{equation}}
\newcommand{\suppcontentssection}[2]{%
  \addvspace{3pt}\noindent\makebox[\linewidth][l]{\hyperref[#1]{\textbf{\ref*{#1}. #2}}\hfill\textbf{\pageref*{#1}}}\par}
\twocolumn[{
\begin{center}{\Large\bfseries Supplementary Material}\end{center}
\begin{minipage}{\textwidth}
\begingroup
\hypersetup{linkcolor=black}
\noindent{\large\bfseries Contents}\par
\smallskip\hrule\medskip
\small
\suppcontentssection{sec:supp_annotation}{Real-capture annotation details}
\suppcontentssection{sec:supp_impl}{Implementation details}
\suppcontentssection{sec:supp_eval}{Evaluation protocol}
\suppcontentssection{sec:supp_runtime}{Runtime}
\suppcontentssection{sec:supp_results}{Additional results}
\medskip\hrule
\endgroup
\end{minipage}\bigskip
}]
\raggedbottom

\section{Real-capture annotation details}
\label{sec:supp_annotation}
This section describes how we annotate hands, objects, contact, and wearable-camera poses from synchronized multiview recordings in EgoWristReal and assess annotation quality.

\paragraph{Participant consent and data release.}
All participants consented to being recorded. To protect their privacy, we will blur faces in publicly released images. We will also release the corresponding 3D hand and object motion assets.

\begin{figure}[!htbp]
\centering
\raisebox{\depth}{\includegraphics[trim=0bp 0bp 900bp 0bp,clip,angle=270,totalheight=0.49\columnwidth]{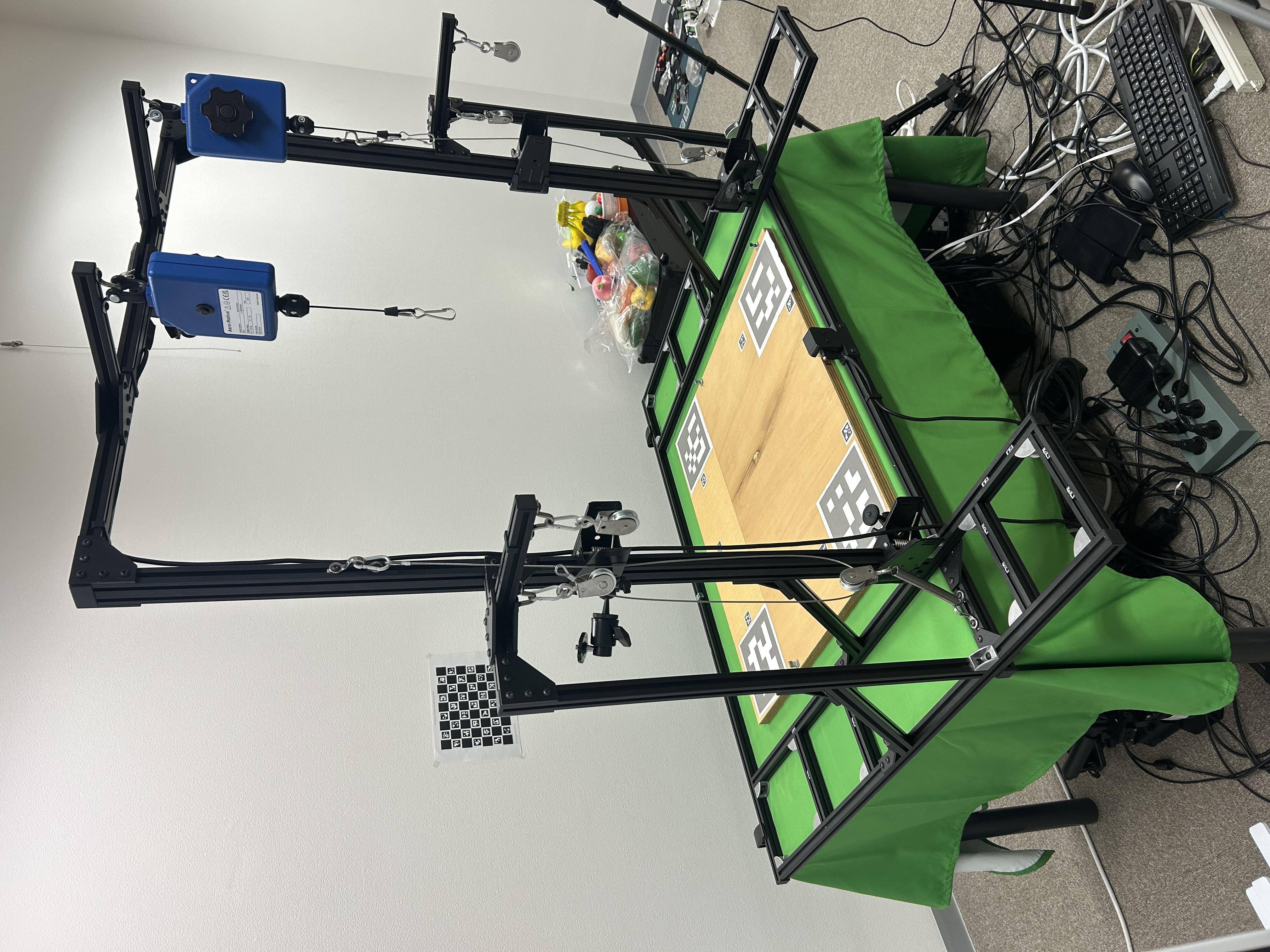}}\hfill
\raisebox{\depth}{\includegraphics[trim=400bp 10bp 490bp 290bp,clip,height=0.49\columnwidth]{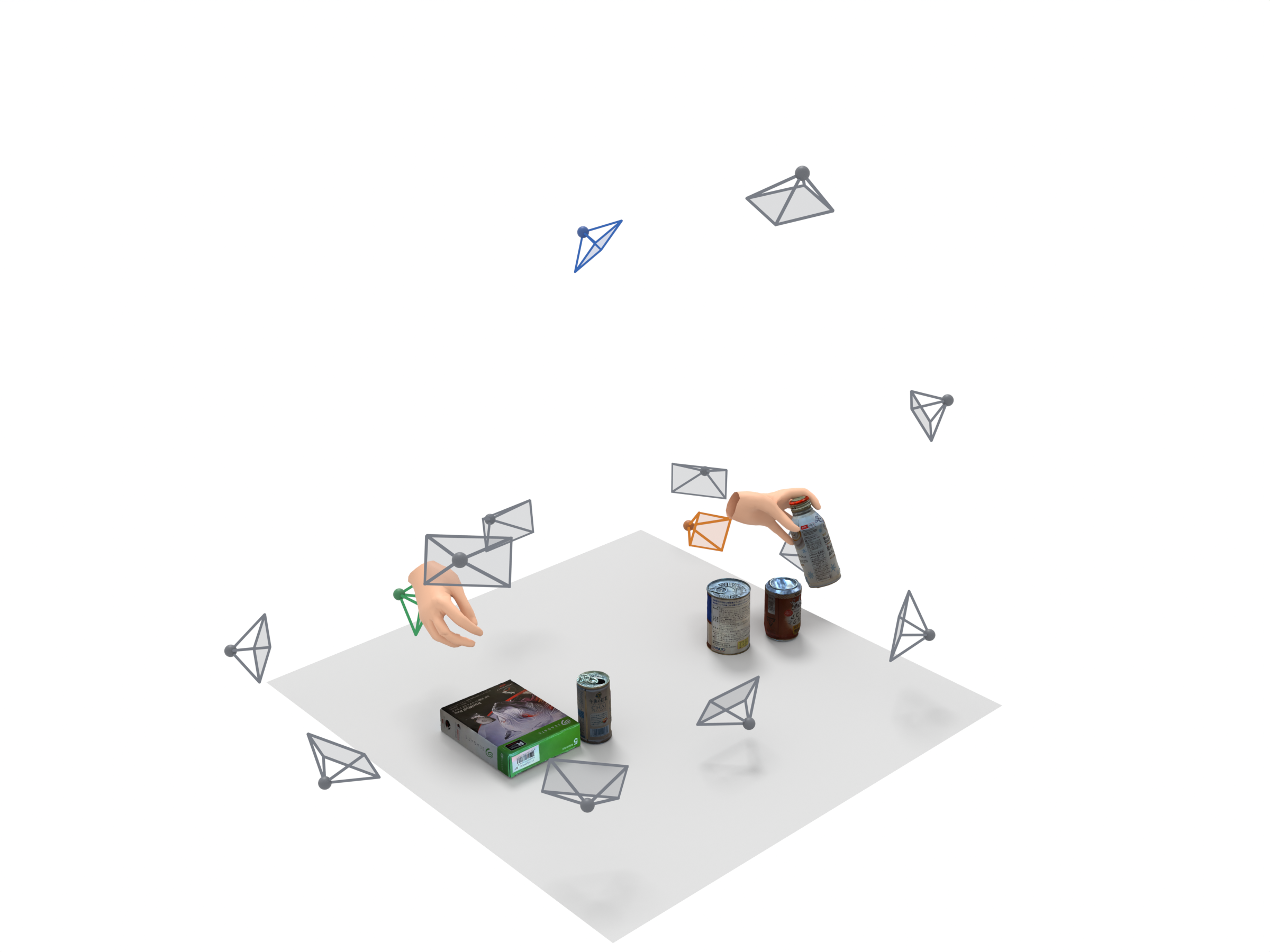}}
\caption{\textbf{EgoWristReal capture setup.} Physical rig (left) and camera layout (right). Gray cameras provide the eleven external annotation views; blue, green, and orange indicate the head and two wrist cameras.}
\label{fig:capture_setup}
\end{figure}

\paragraph{Capture hardware.}
Figure~\ref{fig:capture_setup} shows our capture setup. We recorded head-view RGB video with the fisheye camera of a Project Aria Gen~2 at $2016\times1512$ resolution and 30\,fps. Each wrist carried a band-mounted GoPro and three 24\,mm AprilTags for localization. The median camera-to-wrist distance ranges from 7 to 10\,cm across recordings. Eleven fixed GoPro cameras provided external views. All GoPros recorded $3840\times2160$ video at 59.94\,fps in Wide mode, with electronic stabilization disabled to preserve fixed camera intrinsics.

\paragraph{Evaluation clips.}
We recorded interactions performed by five participants. After synchronization, we select the nearest GoPro frame for each time step on the 30\,Hz head-camera timeline. We retain time steps with valid poses for both wrist cameras and both hands. Hand fits must be supported by at least three fixed views, with reprojection error no greater than 20\,px. We interpolate and flag gaps of up to three time steps; these account for 0.4\% of hand-times. Valid intervals are divided into non-overlapping 150-frame clips, yielding 236 evaluation clips with outputs from all compared methods.

\paragraph{Temporal synchronization.}
Following the QR-based approach of Ego-Exo4D~\cite{egoexo4d}, we use a time-coded QR sequence displayed on a tablet as a shared time reference. We correct each GoPro's time offset and relative clock rate to align its video with the Aria timeline.

\paragraph{Calibration and camera localization.}
We calibrate the fixed cameras using ChArUco bundle adjustment, obtaining a median leave-one-out reprojection error of 1.5\,px. The fixed cameras observe AprilTags attached to the Aria glasses and both wrist cameras. Static AprilTags on the desk provide complementary observations from the wearable cameras; their 3D corner positions are reconstructed from the calibrated fixed views. We calibrate the rigid transform between each wearable camera and its attached tags, then combine these two sources of tag observations to estimate wearable-camera poses. We fuse these estimates with GoPro gyroscope measurements or Aria visual--inertial odometry, as appropriate. Median held-out tag reprojection errors are 1.9\,px for the head camera and 3.1--5.7\,px for the wrist cameras. The resulting wearable poses serve only as evaluation references.

\paragraph{Hand annotation.}
As in SHOW3D~\cite{show3d}, we use multiview triangulation and hand model fitting to obtain 3D hand annotations. We apply the pretrained single-view WiLoR model~\cite{wilor} independently to images from the eleven fixed cameras, then triangulate the predicted 2D keypoints and fit MANO to obtain world-space 3D hand meshes and joints. WiLoR processes the full 4K images, and the Hand Visibility Detector~\cite{handvisibility} estimates per-joint visibility from hand crops. For triangulation, we use pairwise-ray RANSAC with a 25\,mm ray-gap threshold and a 15\,px inlier threshold, followed by robust least-squares refinement. MANO fitting combines 2D and 3D alignment with anatomical and temporal regularization~\cite{taco}. The objective includes a visibility-weighted Geman--McClure reprojection loss~\cite{smplifyx} ($\sigma=15$\,px), a weak Huber loss on the triangulated joints, anatomical joint-limit penalties, and priors on velocity, acceleration, and rotational continuity. For each recording, we select the 30\,s interval containing the most frames in which both hands have at least 15 triangulated joints, and estimate a separate MANO shape vector for each hand from that interval. With these shape vectors fixed throughout the recording, we fit the time-varying pose and translation in 20\,s windows with 1\,s overlap, using 800 Adam iterations per window. After assembling the windows, we smooth the world-space 3D joint and vertex coordinates separately for each hand over contiguous valid intervals using a zero-phase Whittaker smoother. We select the second- or third-order temporal difference penalty and smoothing strength from the estimated motion and noise spectra. This postprocessing smooths only the exported coordinates; the fitted MANO parameters remain unchanged. The median reprojection error in the views used for fitting is 7--9\,px at 4K resolution. Wrist-camera observations are excluded from fitting. For the wrist-view detector consistency check, the median difference between projected annotations and WiLoR detections is 3--5\% of hand size.

\begin{figure*}[t]
\centering
\includegraphics[width=\textwidth]{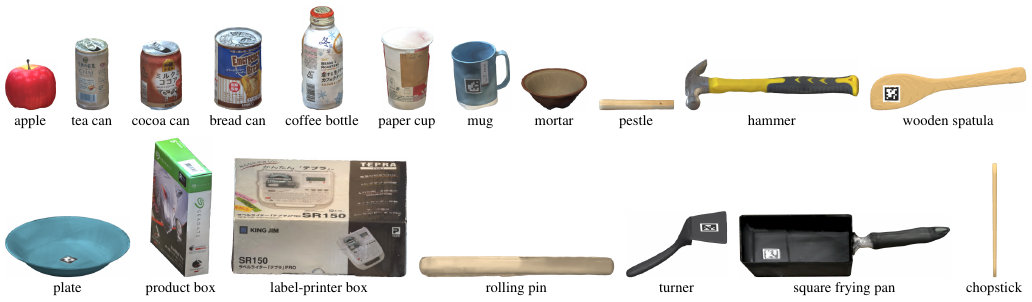}
\caption{\textbf{EgoWristReal objects.} All 18 object types rendered at a common scale. Seventeen objects use textured scans; the chopstick uses an untextured geometric model.}
\label{fig:supp_objects}
\end{figure*}

\paragraph{Object and contact annotation.}
We annotate object motion by fitting the object models in Figure~\ref{fig:supp_objects} to multiview silhouettes. At keyframes, an annotator marks corresponding 2D points on each object in at least two fixed-camera views, identifying the same physical locations across views. We triangulate these correspondences to locate the object in 3D and generate point and bounding-box prompts for SAM~2~\cite{sam2} in the fixed views. SAM~2 then segments and tracks each object in 2D. We check the resulting masks and use them as silhouettes for fitting the object models. Stochastic search estimates 6-DoF object poses in the shared world coordinate system by maximizing multiview silhouette IoU, excluding pixels occluded by the annotated hands. Texture similarity and temporal continuity help resolve ambiguities in the poses of symmetric objects; static segments share a single pose. We retain poses with IoU of at least 0.35 in three or more views and a median IoU of at least 0.5, and interpolate gaps shorter than 1\,s. Valid poses are available for 61\% of object-frames in the annotation version used for the reported evaluations. We define vertex-level contact by a hand-to-object surface distance of at most 10\,mm.

\paragraph{Annotation quality.}
Following HO-Cap~\cite{hocap}, we assess hand-annotation quality against manual 2D labels in 200 images from all eleven fixed cameras. An annotator corrects initial predictions from MediaPipe~\cite{mediapipe} and labels each joint as visible, occluded, or out of frame. The fitted projections are not shown during labeling. We compare the manual labels with projected 3D annotations at the original $3840\times2160$ resolution, using 2,550 visible joints with valid projections. Median errors for the left and right hands are 20.3 and 21.2\,px, respectively. After normalizing each error by the diagonal of the projected hand-joint bounding box, the median errors are 4.3\% and 4.7\% for the left and right hands, respectively.

\section{Implementation details}
\label{sec:supp_impl}
This section describes the implementation of EgoWrist's three components: MVHT for framewise hand pose, the contact head for per-vertex contact, and geometric refinement for world-space hand motion. We first detail the two training stages, then describe inference-time refinement.

\paragraph{Pose training.}
Table~\ref{tab:supp_pose_loss} lists the terms of the pose objective in the main paper. The validity term penalizes crop-camera scales below 0.001 and virtual depths below 0.01\,m. Three-dimensional distances in the smooth-$L_1$ losses are normalized by 0.1\,m, and reprojection uses a virtual camera with a focal length of 5,000 pixels for a $256\times256$ crop. We apply camera supervision to synthetic and ARCTIC samples. For OakInk, the local joint loss uses rigid alignment to the MANO-fit references. Training samples are drawn from EgoWristSynth (50\%) and ARCTIC, DexYCB, H2O, HO3D, and OakInk (10\% each). We then train the contact head with the pose network fixed.

\begin{table}[!t]
\centering\footnotesize
\caption{\textbf{Pose training objective.}}
\label{tab:supp_pose_loss}
\begin{tabular*}{\columnwidth}{@{}l@{\extracolsep{\fill}}lr@{}}
\toprule
Term & Loss & Weight \\
\midrule
\multicolumn{3}{@{}l}{\emph{$\mathcal L_{\mathrm{hand}}$}} \\
\quad Local joints, mesh vertices & smooth-$L_1$ & 1 \\
\quad MANO articulation / shape & MSE & 0.05 / 0.001 \\
\quad Per-view auxiliary joints & smooth-$L_1$ & 0.25 \\
Root-relative joints ($\lambda_{3D}$) & smooth-$L_1$ & 0.5 \\
Root orientation ($\lambda_R$) & rotation MSE & 0.05 \\
Crop-normalized reprojection ($\lambda_{2D}$) & smooth-$L_1$ & 0.5 \\
Validity (scale / depth) & hinge & 0.01 / 0.1 \\
\bottomrule
\end{tabular*}
\end{table}

\paragraph{Contact head.}
\label{sec:supp_contact_training} We train the contact head after pose training, keeping the encoder, fusion layers, and pose decoders fixed. It receives fused pose, shape, and patch tokens from all available views. Linear projections and learned view and position embeddings map these tokens to the contact representation. A single learned query aggregates them through a two-layer transformer decoder, followed by a linear projection to contact logits for the 778 MANO vertices. Attention masks exclude missing views; each wrist view is additionally dropped with probability 0.3 during training.

\paragraph{Contact training data.} Dense contact supervision is derived from hand--object geometry using the same 10\,mm surface-distance criterion as evaluation. We combine synthetic head-and-wrist clips with data from ARCTIC~\cite{arctic}, DexYCB~\cite{dexycb}, HO3D~\cite{ho3d}, H2O~\cite{h2o}, OakInk~\cite{oakink}, OakInk2~\cite{oakink2}, and HOT3D~\cite{hot3d}. Frames are sampled uniformly from official training splits. Contact vertices constitute 19\% of sampled vertices.

\paragraph{Contact objective.} We combine HACO's class-balanced vertex loss~\cite{haco}, $\mathcal{L}_{\mathrm{bal}}$, with a soft-F1 term~\cite{vnet} and a pairwise ranking term~\cite{ranknet}. These terms address class imbalance at the vertex level, encourage overlap with the contact labels, and rank contact vertices above non-contact vertices, respectively. For hand $i$ with vertex logits $z_{ij}$, probabilities $p_{ij}=\sigma(z_{ij})$, and labels $t_{ij}\in\{0,1\}$, we minimize
\begin{equation}
\begin{aligned}
\mathcal{L}_{\mathrm{contact}}={}&\mathcal{L}_{\mathrm{bal}}
+\frac{1}{|\mathcal{I}|}\sum_{i\in\mathcal{I}}\Bigl(1-\frac{2\sum_j p_{ij}t_{ij}}{\sum_j p_{ij}+\sum_j t_{ij}}\Bigr)\\
&+\mathbb{E}_{(a,b)}\bigl[\log\bigl(1+e^{\,z_b-z_a}\bigr)\bigr],
\end{aligned}
\label{eq:supp_contact_loss}
\end{equation}
where $\mathcal{I}$ contains hands with at least one contact vertex. The ranking term samples a contact vertex $a$ and a non-contact vertex $b$ from the batch and encourages a higher logit for $a$. All terms have unit weight. Binary predictions use HACO's probability threshold of 0.52.

\paragraph{Geometric refinement.}
\label{sec:supp_refinement}
We refine each 150-frame clip independently with 500 iterations of Adam. We use MVHT's per-view joint predictions as fixed reprojection targets. Targets from the opposite-arm wrist camera receive a relative weight of 0.25. The robust camera-translation prior uses a scale of 5\,cm, and the soft mount-rigidity term uses a scale of 2\,cm. The prior on hand-rotation corrections and the temporal smoothness term both use an angular scale of 15$^\circ$. The objective also penalizes negative depth and acceleration of the wrist roots and camera centers. The head trajectory remains fixed during refinement; wrist-camera translation corrections help place the hands consistently across views.

\section{Evaluation protocol}
\label{sec:supp_eval}
We specify the data splits and evaluation protocols for hand motion, contact, and training-data ablation.

\paragraph{ARCTIC split.}
We use the official ARCTIC p1 training split for both EgoWristSynth motion sources and real ARCTIC training images, and evaluate on the held-out validation subject s05. Training and evaluation share neither subjects nor sequences. For the other multiview benchmarks, we use the training splits listed in Sec.~\ref{sec:supp_impl} and evaluate on held-out examples.

\paragraph{EgoWristReal pose evaluation.}
We evaluate each method independently on 236 five-second clips (150 frames at 30\,Hz) from five participants, totaling 19.7 minutes on the wearable-video timeline. All recordings share one capture workspace; clips satisfy the annotation-validity criteria in Sec.~\ref{sec:supp_annotation}. We score all annotated hand-times. Missing world-space joints are linearly interpolated for each hand, holding the nearest prediction at clip boundaries. Prediction coverage is 82--100\% (\method{}: 99\%); frames with only a refined wrist position but no articulation are treated as missing. We compute head-view visibility from the annotated hand and object meshes and use the joint-count groups defined in the main paper. We average occlusion-group scores over hand-times and other pose scores over clips. Unless otherwise noted, methods use our VGGT-$\Omega$ head trajectory, estimated jointly from the three videos at 512-pixel resolution. HaWoR uses its released SLAM pipeline, and MINT predicts its own cameras. EgoForce processes raw Aria fisheye images with its native detectors and temporal filter. Wrist hardware often occludes the forearm and causes detection failures.

\paragraph{Matched geometric refinement.}
We also replace MVHT's local hand predictions with WiLoR joint averages while sharing the MVHT 2D targets, camera estimates, and refinement settings. On 46,681 hand-times with native predictions from both methods across 177 held-out clips, the MVHT variant reduces PA-MPJPE by 0.60\,mm. Its WA-MPJPE is 0.03\,mm lower and its W-MPJPE is 1.11\,mm higher.

\paragraph{Contact evaluation.}
We evaluate contact at the 10,481 hand-times for which every object within 150\,mm of the hand has a tracked pose. Evaluation uses reference hand crops and a 10\,mm contact-distance threshold. Our contact head uses the 10\,mm label definition for training. HOPE and HACO are evaluated with their released weights, without additional training.

\paragraph{Multiview comparison.}
We evaluate POEM-v2 with HGGT-estimated extrinsics and released intrinsics. For EgoWristReal's fixed-camera comparison, the three or five input views are drawn from the eleven views used for reference fitting.

\begin{table}[!t]
\captionsetup{hypcap=false}
\centering\footnotesize
\caption{\textbf{Hand-motion runtime} per 5\,s clip (150 frames per camera, three cameras). Top: our stages. Bottom: total runtime per method, including shared hand detection and VGGT-$\Omega$ where the method uses them.}
\label{tab:supp_runtime}
\begin{tabular}{@{}llrr@{}}
\toprule
Stage & Device & s / clip & ms / frame \\
\midrule
Camera trajectories (VGGT-$\Omega$) & GPU & $\approx65$ & 433 \\
Hand detection (3 views) & GPU & 2.8 & 19 \\
MVHT (incl.\ cropping) & GPU+CPU & 13.5 & 90 \\
Geometric refinement & CPU & 2.4 & 16 \\
\midrule
Total & & 83.6 & 557 \\
\bottomrule
\end{tabular}

\vspace{4pt}
\begin{tabular}{@{}llrr@{}}
\toprule
Method & Input & s / clip & ms / frame \\
\midrule
WiLoR + VGGT-$\Omega$ & Head & 71.6 & 477 \\
HaWoR & Head & 12.0 & 80 \\
HandFlow (VGGT-$\Omega$ cameras) & Head & 67.8 & 452 \\
MINT & Head & 5.4 & 36 \\
EgoForce + VGGT-$\Omega$ & Head & 76.4 & 509 \\
\midrule
WiLoR (joint avg.) + VGGT-$\Omega$ & Head+Wrist & 85.6 & 570 \\
POEM-v2 + VGGT-$\Omega$ & Head+Wrist & 99.9 & 666 \\
HGGT + VGGT-$\Omega$ & Head+Wrist & 93.2 & 621 \\
\method{} & Head+Wrist & 83.6 & 557 \\
\bottomrule
\end{tabular}
\end{table}

\begin{table}[!t]
\captionsetup{hypcap=false}
\centering\footnotesize
\caption{\textbf{VGGT-$\Omega$ temporal subsampling} on six runtime clips. Times include interpolation; WA-MPJPE evaluates final hand motion.}
\label{tab:supp_omega_subsample}
\begin{tabular*}{\columnwidth}{@{}l@{\extracolsep{\fill}}rr@{}}
\toprule
Camera input & $\Omega$ time (s) $\downarrow$ & WA-MPJPE (mm) $\downarrow$ \\
\midrule
Every frame & $\approx65$ & 33.31 \\
Every second frame & 18.1 & 33.49 \\
Every third frame & 8.8 & 33.61 \\
\bottomrule
\end{tabular*}
\end{table}

\begin{table*}[!t]
\captionsetup{hypcap=false}
\centering\footnotesize
\caption{\textbf{View-weighted pooling ablation} (PA-MPJPE, mm, $\downarrow$). Both variants are trained with the same attention architecture and matched settings. The EgoWristReal columns evaluate fixed-camera and head-and-wrist inputs without geometric refinement.}
\label{tab:supp_fusion_abl}
\begin{tabular*}{\textwidth}{@{}l@{\extracolsep{\fill}}cccccccc@{}}
\toprule
\multirow{2}{*}{View weights} & \multicolumn{2}{c}{ARCTIC} & \multicolumn{2}{c}{HO3D} & \multicolumn{2}{c}{OakInk} & \multicolumn{2}{c}{EgoWristReal} \\
\cmidrule(lr){2-3}\cmidrule(lr){4-5}\cmidrule(lr){6-7}\cmidrule(l){8-9}
 & 3 views & 8 views & 3 views & 5 views & 2 views & 4 views & Fixed, 5 views & Head+wrist \\
\midrule
Learned (ours) & \textbf{4.99} & \textbf{4.54} & \textbf{5.76} & \textbf{5.60} & \textbf{4.42} & \textbf{4.01} & \textbf{4.02} & 5.95 \\
Uniform & 5.06 & 4.71 & 6.22 & 6.08 & 4.49 & 4.08 & 4.15 & \textbf{5.92} \\
\bottomrule
\end{tabular*}
\end{table*}

\newpage

\section{Runtime}
\label{sec:supp_runtime}
We measure runtime for a 5\,s clip (150 frames per camera, three cameras) on an NVIDIA H200 NVL GPU and an AMD EPYC 9135 CPU (Table~\ref{tab:supp_runtime}). Measurements are averaged over six clips after warm-up, excluding input preparation, video decoding, and model loading. HaWoR's runtime includes its internal image loading and intermediate-file operations. Our offline hand-motion pipeline requires 84\,s per clip, with VGGT-$\Omega$ trajectory estimation accounting for 78\% of the total. Baselines that use VGGT-$\Omega$ head trajectories share this stage, and their totals include it. CPU-side stages were measured on a shared host.

\paragraph{Temporal subsampling of camera inputs.}
Temporal subsampling of VGGT-$\Omega$ inputs reduces the dominant runtime cost (Table~\ref{tab:supp_omega_subsample}). We retain the first and last frames and interpolate translations linearly and rotations with SLERP, while MVHT and refinement use all 150 frames. On the six runtime clips, using every third frame makes trajectory estimation $7.4\times$ faster while increasing WA-MPJPE by 0.30\,mm. Adding the previously measured times for the remaining stages gives an estimated total of 27.5\,s per clip.

\newpage

\section{Additional results}
\label{sec:supp_results}
We present additional ablations, qualitative comparisons, and failure cases.

\paragraph{View-weighted pooling.}
\label{sec:supp_fusion_abl}
Table~\ref{tab:supp_fusion_abl} compares learned view weights with uniform averaging under the same attention architecture, initialization, data, random seed, and schedule, with one run per variant. Learned weighting yields lower errors than uniform averaging on the conventional multiview benchmarks, with the largest difference on HO3D. With head and wrist inputs, learned and uniform pooling obtain 5.95 and 5.92\,mm, respectively. Public WiLoR uses released weights, whereas MVHT's encoder and fusion layers are trained on the data mixture in Sec.~\ref{sec:supp_impl}.

\paragraph{Effect of synthetic training data.}
\label{sec:supp_synth_benefit}
We examine the effect of synthetic supervision by training MVHT with and without synthetic data, without geometric refinement (Table~\ref{tab:supp_synth_benefit}). Synthetic supervision improves accuracy with head-only, same-arm wrist, and combined head-and-wrist inputs.

\paragraph{Training-data ablation.}
To isolate synthetic supervision, we train one MVHT model per data mixture with identical initialization, random seeds, learning rates, and 50k-step schedules. In the real-only condition, the synthetic sampling probability is redistributed across the five real datasets. Both models are evaluated without geometric refinement using the protocol above.

\par\medskip
\begin{table}[!t]
\captionsetup{hypcap=false}
\centering\small
\caption{\textbf{Effect of synthetic training data} on EgoWristReal (PA-MPJPE, mm, $\downarrow$). Each row uses identical inputs and evaluation samples for the two training conditions. Single-wrist rows use the matched subsets of the main-paper wrist comparison.}
\label{tab:supp_synth_benefit}
\begin{tabular*}{\columnwidth}{@{}l@{\extracolsep{\fill}}rr@{}}
\toprule
Input & Real only & + Synth \\
\midrule
Head & 7.19 & \textbf{6.98} \\
Wrist, same arm & 8.12 & \textbf{7.51} \\
Wrist, opposite arm & \textbf{8.27} & 8.47 \\
Head + Wrist & 6.27 & \textbf{5.95} \\
\bottomrule
\end{tabular*}
\end{table}
\par\medskip

\newpage

\paragraph{Single-wrist-view analysis.}
\label{sec:supp_wrist_analysis}
We analyze single-wrist pose estimation under changes in framing, viewing angle, and camera-to-wrist distance. Figure~\ref{fig:supp_wrist_analysis} summarizes framing, distance, and detection results. Comparisons use shared public WiLoR boxes and matched hand-times, as in the main paper.

\noindent\emph{Truncation.} Image truncation is the dominant failure mode. When fewer than half of the joints are in frame, WiLoR's opposite-arm error is 6.7\,mm higher than that for fully framed hands. Fully framed opposite-arm views yield accuracy comparable to that of head views.

\noindent\emph{Viewing angle.} Estimates from grazing same-arm views, where the palm normal is at least 80$^\circ$ from the viewing ray, are less accurate than those from views with angles below 65$^\circ$. Errors are concentrated at the fingertips and thumb.

\noindent\emph{Detection.} Detection failures are concentrated in heavily truncated hands. The official HaMeR crop pipeline (ViTDet and ViTPose) fails on same-arm wrist views, so comparisons use shared WiLoR boxes.

\paragraph{World-space placement.}
The main-paper optimization ablation examines local articulation and world-space placement separately. Wrist observations improve PA-MPJPE before refinement. Multiview geometric refinement reduces world-space error, and adding the attachment constraint further improves placement. The largest world-space gains occur when optimization uses head and wrist observations together. These results show the complementary roles of multiview pose estimation and geometric refinement.

\begin{figure*}[!p]
\captionsetup{hypcap=false}
\captionsetup{hypcap=false}
\centering
\includegraphics[width=.96\textwidth]{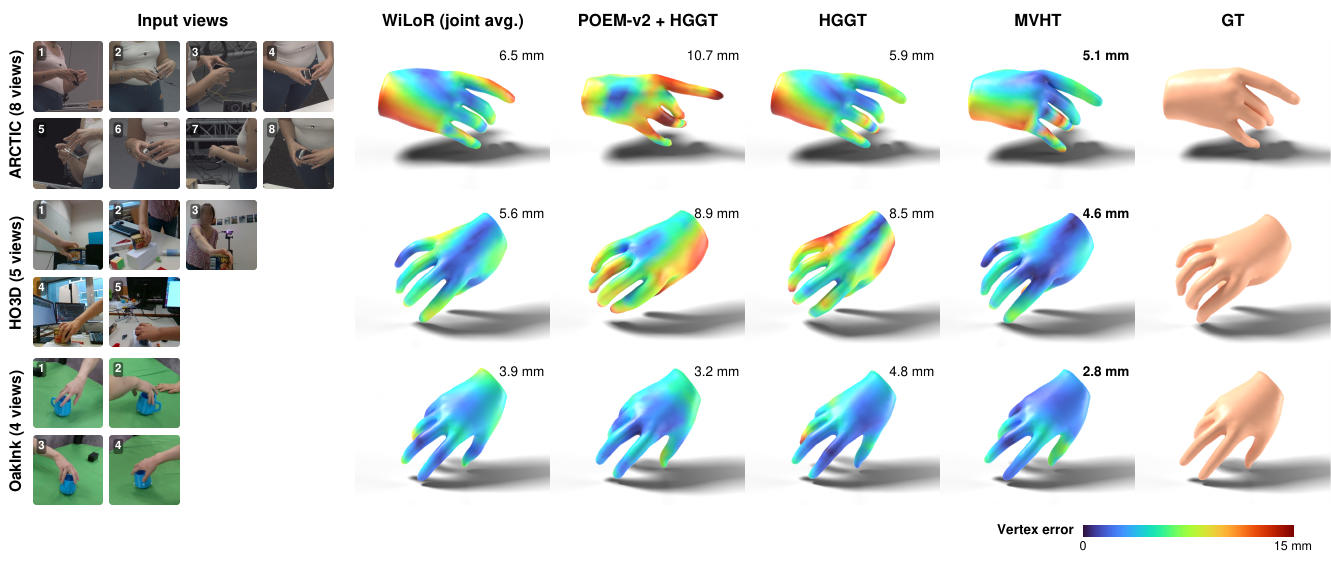}
\caption{\textbf{Qualitative comparison on multiview benchmarks.} Input RGB images are from ARCTIC~\cite{arctic} (8 views), HO3D~\cite{ho3d} (5 views), and OakInk~\cite{oakink} (4 views). Colors indicate per-vertex error after Procrustes alignment (0--15\,mm); numbers report PA-MPJPE (mm), best in bold. GT denotes reference meshes.}
\label{fig:supp_qual_multiview}
\par\vspace{10pt}
\captionsetup{hypcap=false}
\centering
\includegraphics[width=.89\textwidth]{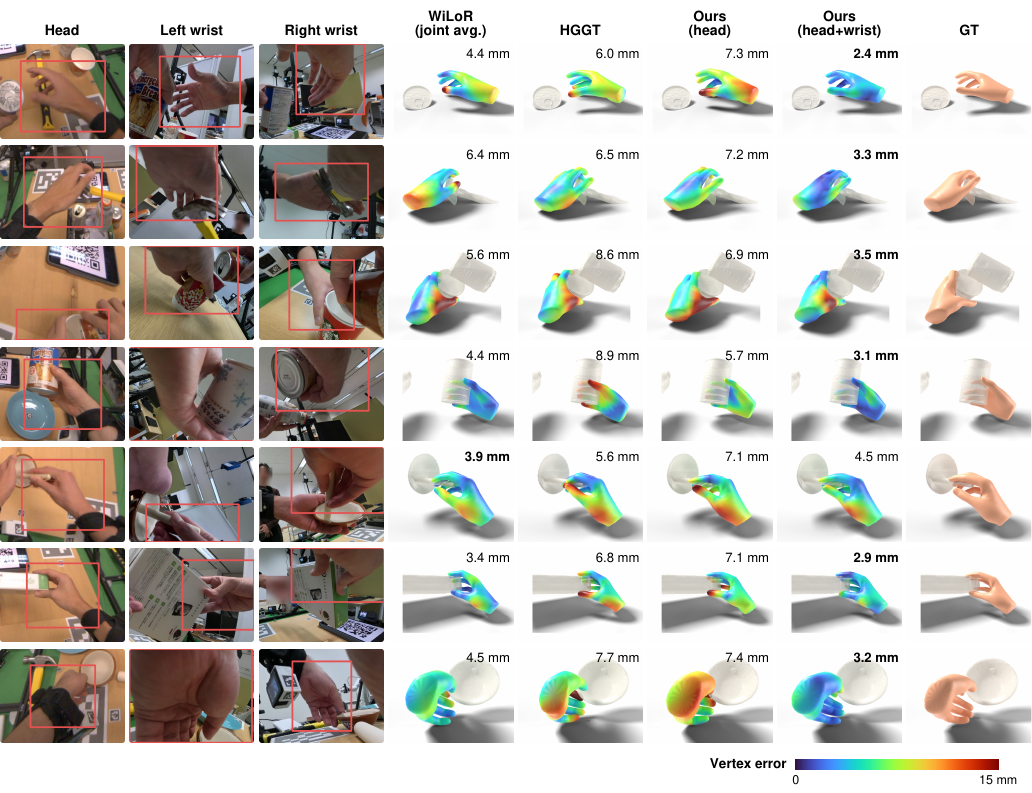}
\caption{\textbf{Comparison of head-only and head-and-wrist reconstruction on EgoWristReal.} Left: head and wrist inputs; red boxes mark the target hand. Right: per-vertex error after Procrustes alignment (0--15\,mm); numbers report PA-MPJPE (mm), best in bold. Faces are blurred.}
\label{fig:supp_qual_pose3view}
\end{figure*}

\begin{figure*}[!p]
\captionsetup{hypcap=false}
\captionsetup{hypcap=false}
\centering
\includegraphics[width=.94\textwidth]{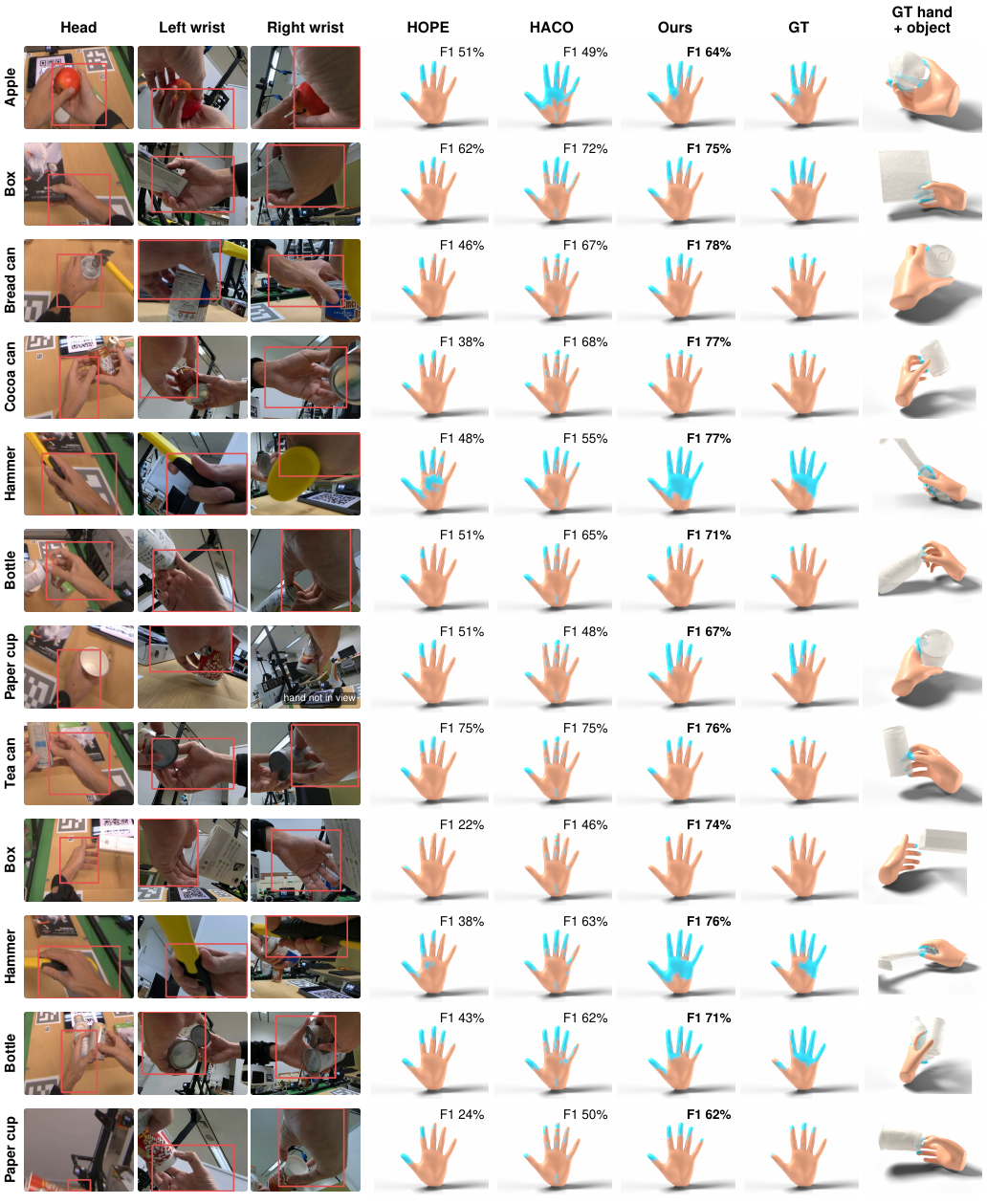}
\caption{\textbf{Contact on EgoWristReal across eight object types.} Left: head and wrist inputs; red boxes mark the target hand. Right: contact predicted by HOPE, HACO, and Ours, and reference (GT) contact, in cyan on the canonical hand; numbers report image-level F1 (\%), best in bold. HOPE and HACO average per-vertex probabilities across available views. The last column shows the reference hand and object at their annotated poses.}
\label{fig:supp_qual_contact_objects}
\end{figure*}

\paragraph{Qualitative comparisons.}
\label{sec:supp_qual_multiview}
\label{sec:supp_qual_pose3view}
\label{sec:supp_qual_contact_objects}
Figures~\ref{fig:supp_qual_multiview} and~\ref{fig:supp_qual_pose3view} compare local hand reconstructions on ARCTIC, HO3D, OakInk, and EgoWristReal; POEM-v2 uses HGGT-estimated extrinsics. Figure~\ref{fig:supp_qual_contact_objects} compares head-and-wrist contact predictions from HOPE, HACO, and our method across eight object types.

\clearpage

\paragraph{Contact ablation.}
\label{sec:supp_contact_abl}
We compare contact losses and input tokens in Table~\ref{tab:supp_contact_abl}. Soft-F1 and ranking primarily improve F1 and AP, respectively. Pose, shape, and patch tokens yield the highest F1, while including camera tokens yields the highest AP.

\par\medskip
\begin{table}[!t]
\captionsetup{hypcap=false}
\centering\small
\caption{\textbf{Contact head ablation} on EgoWristReal with head and wrist inputs (\%, $\uparrow$).}
\label{tab:supp_contact_abl}
\begin{tabular*}{\columnwidth}{@{}l@{\extracolsep{\fill}}cc@{}}
\toprule
Variant & F1 & AP \\
\midrule
\multicolumn{3}{@{}l}{\emph{Loss (pose + patch tokens)}} \\
$\mathcal L_{\mathrm{bal}}$ only & 62.1 & 61.0 \\
+ soft-F1 & 65.4 & 68.3 \\
+ ranking & 65.3 & 71.5 \\
\midrule
\multicolumn{3}{@{}l}{\emph{Tokens (full loss)}} \\
Pose & 64.9 & 71.2 \\
Pose + patch & 65.3 & 71.5 \\
Pose + shape & 65.2 & 71.4 \\
Pose + shape + patch (ours) & \textbf{65.7} & \underline{72.7} \\
Pose + shape + patch + camera & \underline{65.6} & \textbf{73.2} \\
\bottomrule
\end{tabular*}
\end{table}
\par\medskip

\paragraph{Contact-distance threshold.}
\label{sec:supp_contact_thr}
We evaluate our contact head, trained with 10\,mm labels, and the released baselines against reference labels defined at 5, 10, and 15\,mm, keeping all model weights and probability thresholds fixed (Table~\ref{tab:supp_contact_thr}). Our model achieves the highest F1 and AP at all three evaluated distances. Occlusion groups contain different interactions and contact patterns.

\par\medskip
\begin{table}[!t]
\captionsetup{hypcap=false}
\centering\small
\caption{\textbf{Sensitivity to the contact-distance threshold} on EgoWristReal (F1 / AP, \%, $\uparrow$). All methods use head and wrist inputs; HOPE and HACO average probabilities across available views.}
\label{tab:supp_contact_thr}
\begin{tabular*}{\columnwidth}{@{}l@{\extracolsep{\fill}}ccc@{}}
\toprule
Contact distance & HOPE & HACO & Ours \\
\midrule
5\,mm & 41.3 / 38.6 & 43.8 / 35.1 & \textbf{44.7} / \textbf{49.7} \\
10\,mm & 47.8 / 60.8 & 61.7 / 58.1 & \textbf{65.7} / \textbf{72.7} \\
15\,mm & 45.4 / 73.8 & 66.1 / 71.7 & \textbf{71.5} / \textbf{83.4} \\
\bottomrule
\end{tabular*}
\end{table}
\par\medskip

\newpage

\paragraph{Hand detection.}
\label{sec:supp_detection}
We assess synthetic supervision for hand detection by fine-tuning WiLoR on EgoWristSynth with its backbone fixed. Horizontal flips exchange left- and right-hand labels. We evaluate detections on EgoWristReal test clips using class-aware matching at IoU $\geq 0.5$. Reference boxes are obtained by projecting visible hand vertices using the calibrated wearable cameras and depth tests against both hands and tracked objects. Fine-tuning improves wrist-view recall from 69.2\% to 87.2\% (Table~\ref{tab:layout_detection}). All reconstruction experiments in the main paper retain the public detector.

\par\medskip
\begin{table}[!t]
\captionsetup{hypcap=false}
\centering\small
\caption{\textbf{Hand detection on EgoWristReal.} Recall and precision (\%, $\uparrow$). WiLoR$^{*}$ denotes the detector fine-tuned with EgoWristSynth.}
\label{tab:layout_detection}
\begin{tabular*}{\columnwidth}{@{}c@{\hspace{4pt}}l@{\extracolsep{\fill}}rr@{}}
\toprule
& Detector & Recall & Precision \\
\midrule
\multirow{2}{*}{\rotatebox[origin=c]{90}{Head}} & WiLoR & 81.2 & 80.1 \\
 & WiLoR$^{*}$ & \textbf{92.9} & \textbf{96.5} \\
\midrule
\multirow{2}{*}{\rotatebox[origin=c]{90}{Wrist}} & WiLoR & 69.2 & 72.6 \\
 & WiLoR$^{*}$ & \textbf{87.2} & \textbf{88.8} \\
\bottomrule
\end{tabular*}
\end{table}
\par\medskip

\par\medskip
\begin{table}[!t]
\captionsetup{hypcap=false}
\centering\small
\caption{\textbf{Failure breakdown on EgoWristReal.} See Figure~\ref{fig:supp_failures} for examples. PA and WA denote PA-MPJPE and WA-MPJPE (mm, $\downarrow$), pooled over hand-times. Categories are mutually exclusive and assigned in order. Wrong crops have IoU below 0.3 with the reference box or select an incorrect target.}
\label{tab:supp_failures}
\begin{tabular*}{\linewidth}{@{}l@{\extracolsep{\fill}}rrr@{}}
\toprule
Category & Hand-times (\%) & PA & WA \\
\midrule
No view detects the hand & 0.8 & 11.2 & 159.0 \\
Wrist views only & 10.0 & 6.4 & 120.7 \\
Wrong crop & 16.0 & 8.0 & 84.6 \\
High occlusion, correct crops & 17.1 & 5.9 & 37.5 \\
Other hand-times & 56.1 & 5.1 & 37.8 \\
\midrule
All & 100 & 5.9 & 54.5 \\
\bottomrule
\end{tabular*}
\end{table}
\par\medskip

\par\medskip
\noindent\begin{minipage}{\columnwidth}
\captionsetup{hypcap=false}
\centering
\includegraphics[width=\columnwidth]{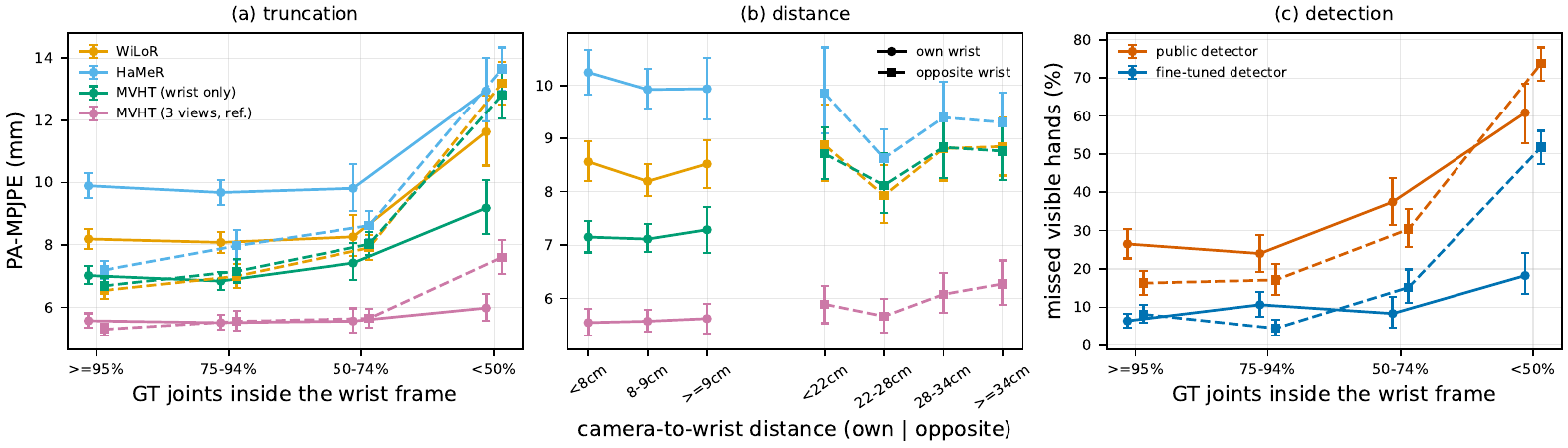}
\captionof{figure}{\textbf{Single-wrist-view analysis} on EgoWristReal: pose error by framing and camera-to-wrist distance (PA-MPJPE, mm), and the fraction of visible hands missed by the detector (\%).}
\label{fig:supp_wrist_analysis}
\end{minipage}
\par

\clearpage

\clearpage

\clearpage

\begin{figure*}[!p]
\captionsetup{hypcap=false}
\captionsetup{hypcap=false}
\centering
\includegraphics[width=.95\textwidth]{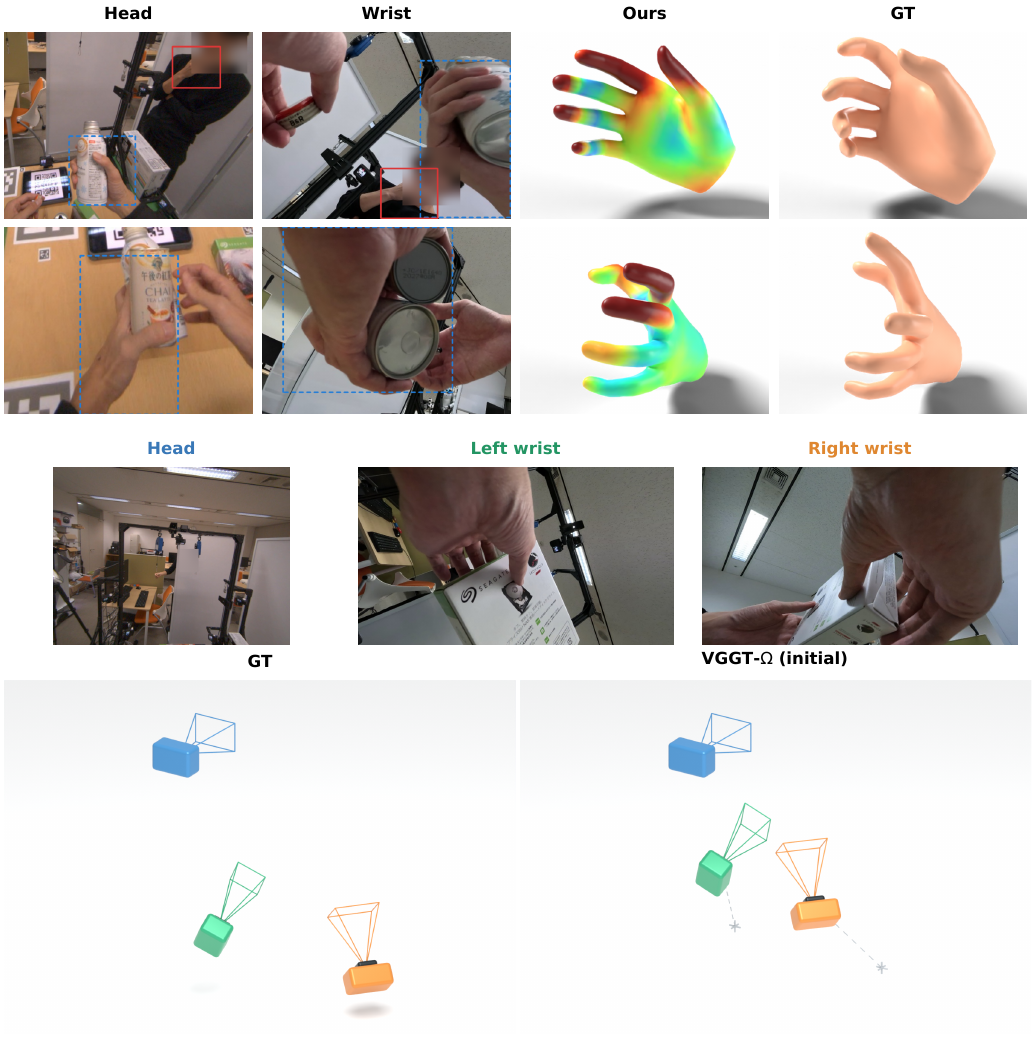}
\caption{\textbf{Failure cases on EgoWristReal.} Top: local-pose failures. Blue dashed boxes indicate target hands; red boxes indicate incorrect detector crops. Mesh colors show Procrustes-aligned vertex errors from blue (0\,mm) to red (15\,mm). Bottom: synchronized inputs and GT (left) versus VGGT-$\Omega$ (right) camera configurations during bimanual box manipulation, shown in a common head-relative frame.}
\label{fig:supp_failures}
\end{figure*}

\end{document}